\pdfoutput=1
\documentclass[10pt,journal,letterpaper]{IEEEtran}
\usepackage[letterpaper,margin=1in]{geometry}
\usepackage{amsmath}
\usepackage{graphicx}
\usepackage{tabularx}
\usepackage{booktabs}
\usepackage{tikz}
\usepackage{cite}
\usepackage{stfloats}
\usepackage{needspace}
\usepackage[hidelinks]{hyperref}
\newcommand{\ICETableNoteFont}{\fontsize{5.8}{6.8}\selectfont}
\newcommand{\ICEModelCite}[1]{\nobreak\hspace{1.2pt}{\normalfont\fontsize{6.2}{7.2}\selectfont\cite{#1}}}

\definecolor{ICEplot}{HTML}{0F8564}
\newcommand{\ICEPairKey}{%
  \begin{tikzpicture}[baseline=-1.2pt]
    \node[inner sep=0pt,font=\fontsize{6.6}{7.4}\selectfont]
      {\tikz[baseline=-.5ex]\draw[draw=ICEplot,fill=white,line width=.45pt] (0,0) circle[radius=1.35pt];\,Raw\quad
       \tikz[baseline=-.5ex]\fill[ICEplot] (0,0) circle[radius=1.35pt];\,+ICE};
  \end{tikzpicture}}
\newcommand{\ICEPairAxis}{%
  \begin{tikzpicture}[x=1.09pt,y=1pt,baseline=-1.2pt]
    \path[use as bounding box] (36,-1) rectangle (104,4.8);
    \foreach \gx in {40,60,80,100}
      \node[inner sep=0pt,font=\fontsize{6.3}{7.2}\selectfont] at (\gx,1.7) {\gx};
  \end{tikzpicture}}
\newcommand{\ICEExpertPair}[2]{%
  \begin{tikzpicture}[x=1.09pt,y=1pt,baseline=-2.1pt]
    \path[use as bounding box] (36,-3.6) rectangle (104,3.6);
    \begin{scope}[overlay]
      \foreach \gx in {40,60,80,100}
        \draw[black!15,line width=.28pt] (\gx,-6.8) -- (\gx,6.8);
      \draw[ICEplot!83,line width=.65pt] (#1,0) -- (#2,0);
      \draw[draw=ICEplot,fill=white,line width=.55pt] (#1,0) circle[radius=1.53pt];
      \fill[ICEplot] (#2,0) circle[radius=1.57pt];
    \end{scope}
  \end{tikzpicture}}
\newcommand{\ICEDicePair}[2]{%
  \begin{tikzpicture}[x=.86667pt,y=1pt,baseline=-3.9pt]
    \path[use as bounding box] (40,-8) rectangle (100,4.5);
    \draw[black!22,line width=.28pt] (40,1.1) -- (100,1.1);
    \draw[ICEplot,line width=.5pt] (#1,1.1) -- (#2,1.1);
    \draw[draw=ICEplot,fill=white,line width=.47pt] (#1,1.1) circle[radius=1.42pt];
    \fill[ICEplot] (#2,1.1) circle[radius=1.10pt];
    \node[inner sep=0pt,font=\fontsize{6.6}{7.2}\selectfont] at (70,-4.5)
      {#1\(\,\to\,\)#2};
  \end{tikzpicture}}
\newcommand{\ICEOverall}[2]{%
  \begin{tikzpicture}[x=1pt,y=1pt,baseline=-3.9pt]
    \path[use as bounding box] (-35.5,-8) rectangle (35.5,4.5);
    \node[inner sep=0pt,font=\bfseries\fontsize{6.6}{7.2}\selectfont] at (0,1.7) {External overall};
    \node[inner sep=0pt,font=\fontsize{6.6}{7.2}\selectfont] at (0,-4.5) {#1\(\,\to\,\)#2};
  \end{tikzpicture}}

\definecolor{ICEraw}{HTML}{909AA1}
\newcommand{\ICEAxisFont}{\fontsize{6.1}{7.0}\selectfont}
\newcommand{\ICERangeKey}{%
  \begin{tikzpicture}[x=1pt,y=1pt,baseline=-1.7pt]
    \node[inner sep=0pt,font=\ICEAxisFont] at (0,0)
      {\tikz[baseline=.55ex]\draw[ICEraw,line width=.5pt] (0,0)--(8pt,0);\,Raw\quad
       \tikz[baseline=.55ex]\draw[ICEplot,line width=1.1pt] (0,0)--(8pt,0);\,\,+ICE};
  \end{tikzpicture}}
\newcommand{\ICERangeAxis}{%
  \begin{tikzpicture}[x=1.16pt,y=1pt,baseline=-1.4pt]
    \path[use as bounding box] (41,-1) rectangle (94,4.5);
    \foreach \gx in {45,60,75,90}
      \node[inner sep=0pt,font=\ICEAxisFont] at (\gx,1.7) {\gx};
  \end{tikzpicture}}
\newcommand{\ICERangePlot}[4]{%
  \begin{tikzpicture}[x=1.16pt,y=1pt,baseline=-2.25pt]
    \path[use as bounding box] (41,-3.75) rectangle (94,3.75);
    \foreach \gx in {45,60,75,90}
      \draw[black!15,line width=.26pt] (\gx,-3.75) -- (\gx,3.75);
    \draw[ICEraw,line width=.57pt] (#1,1.65) -- (#2,1.65);
    \foreach \gx in {#1,#2}
      \draw[draw=ICEraw,fill=white,line width=.45pt] (\gx,1.65) circle[radius=.77pt];
    \draw[ICEplot,line width=1.06pt,line cap=round] (#3,-1.65) -- (#4,-1.65);
    \foreach \gx in {#3,#4}
      \fill[ICEplot] (\gx,-1.65) circle[radius=.88pt];
  \end{tikzpicture}}
\newcommand{\ICEGainAxis}{%
  \begin{tikzpicture}[x=12pt,y=1pt,baseline=-1.4pt]
    \path[use as bounding box] (-.20,-1) rectangle (4.35,4.5);
    \foreach \gx in {0,1,2}
      \node[inner sep=0pt,font=\fontsize{7.5}{8.4}\selectfont] at (\gx,1.7) {\gx};
  \end{tikzpicture}}
\newcommand{\ICEGainBar}[2]{%
  \begin{tikzpicture}[x=12pt,y=1pt,baseline=-2.25pt]
    \path[use as bounding box] (-.20,-3.75) rectangle (4.35,3.75);
    \foreach \gx in {1,2}
      \draw[black!17,line width=.25pt] (\gx,-3.75) -- (\gx,3.75);
    \draw[black!42,line width=.36pt] (0,-3.75) -- (0,3.75);
    \draw[ICEplot,line width=2.25pt] (0,0) -- (#1,0);
    \node[anchor=east,inner sep=0pt,text=ICEplot,
      font=\fontsize{8.7}{9.5}\selectfont] at (4.35,0) {#2};
  \end{tikzpicture}}
\newcommand{\icescore}[2]{#1\ensuremath{{}_{#2}}}
\newcommand{\ICEAlphaStrip}[3]{%
  \begin{tikzpicture}[x=30pt,y=1pt,baseline=-2.2pt]
    \path[use as bounding box] (-.025,-2.6) rectangle (1.52,3.5);
    \draw[black!24,line width=.37pt] (0,0)--(1,0);
    \foreach \gx in {0,.20,.50,.80,1}
      \draw[black!44,line width=.38pt] (\gx,-.95)--(\gx,.95);
    \draw[ICEplot,line width=.95pt,line cap=round] (#1,0)--(#3,0);
    \fill[ICEplot] (#2,0) circle[radius=1.52pt];
    \node[anchor=base west,text=ICEplot,inner sep=0pt,font=\fontsize{7}{7}\selectfont]
      at (1.10,-2.2) {\pgfmathprintnumber[fixed,precision=2,fixed zerofill]{#2}};
  \end{tikzpicture}}

\newcommand{\ICETitleFirst}{ICE: One Input Corrector for Many}
\newcommand{\ICETitleSecond}{Frozen Models Across Unseen Domains}
\newcommand{\ICETitle}{\ICETitleFirst\space\ICETitleSecond}
\title{\resizebox{.98\textwidth}{!}{\huge ICE: One \textbf{I}nput \textbf{C}orrector for Many Froz\textbf{e}n Models Across Unseen Domains}}
\hypersetup{
    pdftitle={\ICETitle},
    pdfsubject={Input-space calibration for frozen segmentation experts},
    pdfauthor={Xintao Pang, Wei Li, Sihan Huang, Ting Qiu, Luyi Han, Yue Sun, Cheng Lu, Aaron Fenster, Chan-Tong Lam, Tao Tan},
    pdfkeywords={Cross-architecture reuse, domain generalization, image segmentation, input-space calibration}
}
\author{%
Xintao Pang, Wei Li, Sihan Huang, Ting Qiu, Luyi Han,\\
Yue Sun, Cheng Lu, Aaron Fenster, Chan-Tong Lam, and Tao Tan%
\thanks{%
This work was supported in part by the Shenzhen Medical Research Fund
under Grant D2501013, in part by the Science and Technology Development
Fund of Macao under Grant 0041/2023/RIB2, and in part by the Macao
Polytechnic University under Grant RP/FCA-13/2026.
(Corresponding author: Tao Tan.)
}%
\thanks{%
Xintao Pang, Sihan Huang, Ting Qiu, Luyi Han, Yue Sun, Chan-Tong Lam, and
Tao Tan are with the Faculty of Applied Sciences, Macao Polytechnic University,
Macao 999078, China
(e-mail: p2424471@mpu.edu.mo; p2625684@mpu.edu.mo; p2311772@mpu.edu.mo;
lyhan@mpu.edu.mo; yuesun@mpu.edu.mo; ctlam@mpu.edu.mo; taotan@mpu.edu.mo).
}%
\thanks{%
Wei Li is with the Department of Medical Ultrasonics, the First Affiliated
Hospital of Sun Yat-sen University, Guangzhou 510080, China
(e-mail: liwei259@mail.sysu.edu.cn).
}%
\thanks{%
Cheng Lu is with the Department of Radiology, Guangdong Provincial People's
Hospital (Guangdong Academy of Medical Sciences), Southern Medical University,
Guangzhou 510080, China
(e-mail: lucheng@gdph.org.cn).
}%
\thanks{%
Aaron Fenster is with the Departments of Medical Biophysics and Medical
Imaging, Western University, and Robarts Research Institute, London, ON, Canada
(e-mail: afenster@robarts.ca).
}%
}

\begin{document}

\maketitle

\begin{abstract}
Segmentation models often degrade under imaging shifts in unseen domains, yet
requiring each predictor to absorb these shifts through its own
parameters or internal representations ties robustness to individual weights.
Rather than adapting every deployed model separately, decoupling imaging-shift
adaptation into the shared input space allows multiple frozen experts to reuse
one structure-preserving correction without overfitting to a single
architecture. We introduce ICE, an \textbf{I}nput \textbf{C}orrector
for froz\textbf{E}n segmenters trained on source-domain data with feedback
from a small set of heterogeneous frozen representative experts. ICE first
corrects shifted inputs against a fixed primary-source reference under
structure-preserving constraints. It then calibrates a shared decoder and
per-image blending gate using source pixel annotations and multi-objective
gradient coordination across the representative experts. At inference, each
image or video frame is corrected once without target-domain optimization and
passed directly into the native pipelines of unseen frozen experts. For
cardiac, breast, and thyroid ultrasound, separately trained correctors improve
Dice in 102 of 104 external combinations across held-out architectures
including CNNs, Transformers, state-space models, and video networks, with
mean gains of 5.79 to 20.34 percentage points. On natural-image salient object
detection (SOD), the framework improves maxF in 30 of 32 external combinations
across eight held-out configurations, with a mean gain of 1.17 percentage
points. Code is available at \url{https://github.com/PXinTao/ICE}.
\end{abstract}

\begin{IEEEkeywords}
Cross-architecture reuse, domain generalization, image segmentation, input-space calibration.
\end{IEEEkeywords}

\needspace{4\baselineskip}
\section{Introduction}
\label{sec:introduction}

\IEEEPARstart{S}{pecialized} expert models have been developed for the same visual tasks and clinical applications. These models can predict accurately in their source domains, but their performance often drops substantially when scanners, probes, or acquisition conditions change. This is particularly evident in dense prediction tasks such as ultrasound segmentation, which are sensitive to imaging physics~\cite{su2023rethinking}. In practice, existing expert weights typically remain fixed, while the cost of retraining and maintaining individual experts for new domains grows with the number of models. This raises a question: why must imaging-shift adaptation be borne internally by each segmentation model, rather than decoupled into the shared input space so that multiple frozen experts can reuse a single correction directly?

\begin{figure}[!t]
  \centering
  \includegraphics[width=\columnwidth]{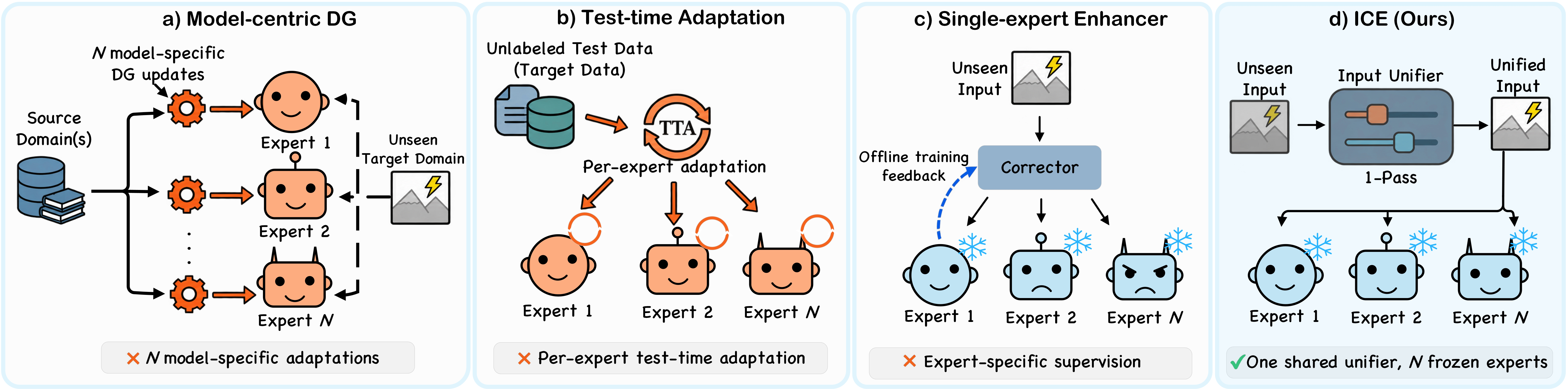}
  \caption{Comparison of generalization paradigms. Model-centric DG requires
  separate per-architecture updates, TTA adds online adaptation overhead on
  target data, and single-expert enhancers rely on single-model feedback that
  limits cross-architecture transfer. In contrast, ICE learns a shared one-pass
  input unifier from multiple frozen heterogeneous experts to support unseen
  frozen experts without test-time adaptation.}
  \label{fig:domain-shift-routes}
\end{figure}

Existing domain generalization methods mitigate distribution shifts, but most assume that each predictor must handle imaging variations within its own network. Whether through data and feature augmentation~\cite{su2023rethinking,zhou2021mixstyle}, training strategies for small source datasets~\cite{chen2024small}, or internal adapters attached to frozen vision foundation models~\cite{wei2024stronger}, the resulting improvements remain tied to a particular predictor's weights or internal architecture. Extending these strategies to another expert with fixed weights therefore requires a separate round of training or adaptation.

As illustrated in Fig.~\ref{fig:domain-shift-routes}, imaging-shift adaptation can be moved to the shared image space before expert-specific preprocessing to correct appearance differences directly. Because experts for the same task start from the same image or video frame even when their architectures and preprocessing differ, resolving imaging shifts at the input allows multiple frozen models to retain their original weights and inference procedures. Prior input adaptation methods have improved frozen predictors by modifying test images~\cite{gao2023back}, and transferable visual prompting has shown that pixel-space transformations can transfer across models~\cite{zhang2024transferability}. Much of this work studies a single predictor or focuses on high-level recognition. Fine-grained segmentation with multiple experts adds demands on boundary fidelity and compatibility across models.

Two challenges arise when learning a shared input correction for segmentation. First, making an image look more like the source domain does not ensure that fine structures and segmentation boundaries are retained. Unconstrained pixel changes can alter structures that matter to the task. Second, different networks can respond differently to the same image change. A correction trained using feedback from a single expert may depend on that model's particular responses and cause negative transfer when applied to other experts~\cite{zhang2024transferability}. A shared correction must therefore limit structural changes while learning image adjustments that benefit different experts on the task.

We propose ICE, an \textbf{I}nput \textbf{C}orrector for froz\textbf{E}n
segmenters. Specifically, ICE generalizes along two complementary dimensions.
At the input level, ICE learns to correct imaging differences across domains,
mapping heterogeneous appearances into a shared image space aligned with the
segmentation task. At the model level, ICE uses task gradients from heterogeneous
frozen experts to learn how different architectures respond to the same image
changes. This enables a single corrector to accommodate different experts'
segmentation needs and transfer to architectures held out from calibration.
Using primary and auxiliary source images together with
label-preserving perturbations, ICE separates spatial content from imaging
appearance and corrects shifted inputs against a fixed primary-source reference
under content preservation and adaptive magnitude control. It then calibrates
the shared correction using a small set of heterogeneous frozen representative
experts trained only on the primary source, evaluating their predictions
against shared pixel annotations and balancing their updates via
multi-objective gradient coordination. At inference, each test image or video
frame is corrected once and routed directly into the native pipelines of unseen
frozen experts for the same task, without modifying their weights or performing
target-domain test-time optimization.

We train separate ICE correctors for cardiac, breast, and thyroid ultrasound
segmentation and extend the approach to natural-image salient object detection
(SOD), evaluating reuse across 39 held-out expert configurations (CNNs,
Transformers, state-space models, and video networks) and 136 cross-model,
cross-domain external combinations. ICE improves 132 of these 136 combinations,
with mean Dice gains of 5.79 to 20.34 percentage points across the three
ultrasound tasks and direct transfer to held-out cardiac video experts, while
yielding consistent gains over strong raw baselines on SOD. Notably, cardiac and
thyroid correctors trained on only 1,160 and 537 source images generalize across
4,020 and 5,013 external images, respectively. Our main contributions are as
follows:
\begin{itemize}
    \item We decouple imaging-shift adaptation from individual model weights into the shared image space before expert-specific preprocessing, allowing multiple frozen experts to reuse one learned correction directly.
    \item We introduce ICE, combining structure-preserving reference alignment, input-adaptive gating, and multi-objective gradient coordination across heterogeneous frozen experts to handle appearance shifts without single-architecture bias.
    \item Across 39 held-out static and video configurations and 136 external combinations spanning three ultrasound tasks and RGB SOD, ICE improves 132 combinations and surpasses per-model joint retraining on external cardiac cohorts.
\end{itemize}

\section{Related Work}
\label{sec:related-work}

\subsection{Input Adaptation and Transferable Visual Prompting}
Input-space adaptation transforms images before they enter downstream predictors, mitigating distribution shifts without modifying model internals. One group of methods performs adaptation at test time or using target-domain data, including iterative test-image purification with a source-trained diffusion model in Back to the Source~\cite{gao2023back}, test-time MRI appearance harmonization in Harmonizing Flows~\cite{beizaee2025harmonizing}, frequency-prompt learning on unlabeled target images in FVP~\cite{wang2023fvp}, and per-image batch-normalization alignment in VPTTA~\cite{chen2024vptta}. These approaches either require access to target-domain samples or introduce per-image iterative optimization at inference.

To avoid test-time optimization, another line of work learns visual prompts offline and applies them in a single forward pass at inference. VPT freezes the vision backbone while inserting learnable tokens into the Transformer input sequence, which still relies on internal token interfaces~\cite{jia2022visual}. Input-level prompting operates directly in pixel space, such as adding learnable pixel perturbations~\cite{bahng2022exploring} or training prompts via diversity-aware meta-learning in DAM-VP~\cite{huang2023diversity}. Extending this direction to unseen domains, A2XP fuses multi-source prompts conditioned on each input image for frozen classifiers~\cite{yu2024a2xp}, and SAGE trains border-prompt generators on stylized source variants and fuses them per image~\cite{li2026sage}; however, its cross-domain segmentation experiments are conducted on a single frozen segmenter and do not examine whether the learned prompts transfer across segmenters.

A few studies explore cross-model transfer of input transformations. TVP shows that pixel prompts can transfer across multimodal large language models, focusing on visual recognition~\cite{zhang2024transferability}. In ultrasound segmentation, PDU validates structure-constrained input unification across six architectures~\cite{pang2026pdu}, yet it still trains segmenters in the unified domain rather than applying unified inputs directly to existing models trained on raw source images.

\subsection{Task-Driven Image Enhancement}
Image restoration optimized solely for visual fidelity does not necessarily improve downstream predictions on degraded inputs~\cite{liu2021benchmarking,liu2020connecting}. Task-driven image enhancement therefore uses downstream task supervision to guide front-end transformations. One class of methods jointly optimizes the enhancement front end and the downstream predictor. For example, IA-YOLO trains differentiable image-processing modules end-to-end with an object detector for adverse weather and low-light conditions~\cite{liu2022image}, and JOANet cascades and jointly trains a super-resolution front end with a segmentation network~\cite{qiu2025joanet}. Although joint optimization aligns the front end with downstream objectives, it updates downstream weights and cannot leave existing predictors unchanged.

Another class of methods keeps the downstream network fixed while training the front end. Liu et al. combine a denoising objective with task loss from a fixed high-level vision network to update only the denoiser, and show that the trained denoiser can be paired with other pretrained networks without fine-tuning either module~\cite{liu2020connecting}. URIE trains a selective enhancement module under supervision from a fixed recognition network so that enhanced degraded images can be used by existing downstream models without retraining~\cite{son2020urie}. GradProm guides an image enhancer using task gradients backpropagated from a single frozen auxiliary network~\cite{zhang2025gradprom}. UniRestore restores images with a diffusion prior and adapts restoration outputs via task prompts, yet its segmentation feedback during training still comes from a single fixed segmenter~\cite{chen2025unirestore}. Thus, while prior work demonstrates that an enhancer trained with a fixed downstream model can transfer across models, it does not coordinate task feedback from multiple heterogeneous segmenters during training.

\subsection{Model-Centric Domain Generalization for Segmentation}
Model-centric domain generalization improves single-predictor robustness on
unseen domains using only source data. One line of work expands appearance
diversity through location- and scale-based medical intensity augmentation in
SLAug~\cite{su2023rethinking}, texture randomization and style hallucination
in GTR~\cite{peng2021global} and SHADE~\cite{zhao2022style}, or feature-space
style mixing in MixStyle~\cite{zhou2021mixstyle} and
FAMix~\cite{fahes2024simple}. Another suppresses domain-sensitive features via
selective whitening in ISW~\cite{choi2021robustnet}, class-level alignment in
SAN-SAW~\cite{peng2022semantic}, and sensitivity-guided whitening in
DIRL~\cite{xu2022dirl}. Beyond augmentation and whitening, DCAC introduces
content- and domain-conditioned dynamic convolutions~\cite{hu2023domain}, Rein
refines features within a frozen vision backbone~\cite{wei2024stronger}, and
Med-SA attaches lightweight internal adapters to SAM for medical
segmentation~\cite{wu2025medical}. Although these strategies apply across
architectures, their gains remain tied to each model's updated weights or
internal modules, so applying them to another frozen expert requires separate
retraining. This model-centric route is orthogonal to, and potentially
complementary with, reusable input-space calibration for frozen experts.

\section{Method}
\label{sec:method}

\subsection{Overview}
\label{sec:overview}

\begin{figure*}[!t]
  \centering
  \includegraphics[width=\textwidth]{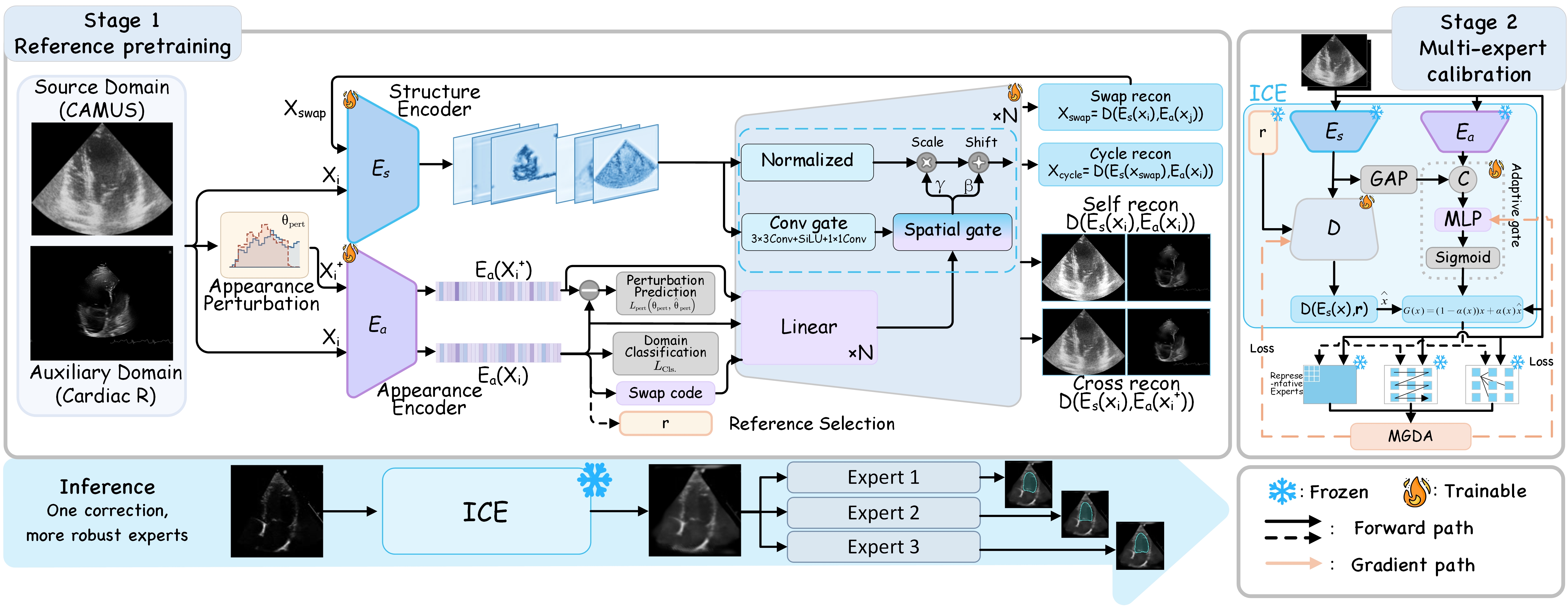}
  \caption{Overview of ICE. \textbf{Stage~1 (Reference pretraining):}
  ICE uses primary and auxiliary source images and their perturbed views to
  learn separate structure and imaging representations and train a spatially
  modulated decoder through self-reconstruction, cross-code reconstruction,
  and code swapping with cycle reconstruction. A fixed imaging reference $r$
  is then selected from the primary source.
  \textbf{Stage~2 (Multi-expert calibration):} With both encoders and $r$
  fixed, ICE uses MGDA to coordinate gradients from heterogeneous frozen
  representative experts and update only the decoder and adaptive blending gate.
  \textbf{Inference:} ICE corrects each unseen input once, and the same corrected
  image is passed to multiple held-out experts through their original
  preprocessing pipelines.}
  \label{fig:overview}
\end{figure*}

As illustrated in Fig.~\ref{fig:overview}, rather than embedding shift
adaptation into downstream weights, ICE decouples reference-guided appearance
correction from multi-expert task calibration into two stages to limit
structural distortion without overfitting a single architecture. The first stage
uses source images and label-preserving perturbations to learn spatial-content
and shift-sensitive imaging representations, pretrains the decoder, and fixes a
single primary-source reference to align shifted inputs. The second stage
freezes both encoders and the reference, introduces an input-conditioned
per-image blending gate $\alpha(x)$ to modulate correction strength, and
updates only the decoder and gate under multi-expert task feedback. Frozen representative
experts with distinct architectures retain their native preprocessing and
evaluate raw and corrected views against shared pixel annotations, combining
degradation penalties and image preservation constraints while coordinating
their gradients in the shared parameter space. At inference, neither the
representative experts nor target-domain optimization is needed; each test
image or video frame is corrected once and routed directly into the original
input pipeline of unseen frozen experts for the same task.

\subsection{Structure-Preserving Reference Correction}
\label{sec:reference-correction}

Changes in imaging appearance can also alter the edges and local contrast that segmentation depends on. ICE uses a structure encoder $E_s$ to extract multi-scale spatial features from an input image $x$ and an imaging encoder $E_a$ to summarize image statistics and global features into an imaging code. A decoder $D_\psi$ fuses the spatial features across scales via spatially gated scale-and-shift modulation conditioned on this code. With self-reconstruction alone, the decoder may still reproduce the input appearance solely from the spatial features, leaving the imaging code unused.

To train the decoder to alter appearance according to the imaging code, we apply label-preserving imaging perturbations to each source image $x$ to produce a view $x^+$ with unchanged spatial layout and pixel annotations. Two reconstructions share the same spatial features and differ only in the imaging code,
\begin{equation}
\begin{aligned}
\hat{x} &= D_\psi\!\left(E_s(x), E_a(x)\right), \\
\hat{x}^{+} &= D_\psi\!\left(E_s(x), E_a(x^+)\right).
\end{aligned}
\end{equation}
Self-reconstruction targets $x$ using pixel, structural similarity, and edge losses. Cross-code reconstruction targets $x^+$ with pixel loss, while the ultrasound models additionally include structural similarity and edge losses. Because both decodings receive identical spatial features, reconstructing the perturbed appearance requires the decoder to respond to the change in the imaging code.

To enforce factorized representations, we regularize both branches during reconstruction. On the structure branch, an auxiliary segmentation head supervised by source pixel annotations anchors task geometry, while perturbation consistency between $E_s(x)$ and $E_s(x^+)$, flip equivariance, and variance regularization keep spatial features invariant to appearance shifts. On the imaging branch, source-domain identity and perturbation-parameter prediction from $E_a(x^+) - E_a(x)$ make the code sensitive to acquisition shifts, and decoding $x$ and $x^+$ under the same imaging code constrains their outputs to match.

Synthetic perturbations cover only predefined appearance variations. To train the decoder with imaging codes from real images, we take another source image $x'$ from the same batch, combine its imaging code with the spatial features of $x$, and swap back to the original code for cycle reconstruction,
\begin{equation}
\begin{aligned}
x_{\mathrm{swap}} &= D_\psi\!\left(E_s(x), E_a(x')\right), \\
\hat{x}_{\mathrm{cyc}} &= D_\psi\!\left(E_s(x_{\mathrm{swap}}), E_a(x)\right).
\end{aligned}
\end{equation}
Because $x_{\mathrm{swap}}$ has no pixel ground truth, we constrain its re-encoded spatial features to remain close to $E_s(x)$, its re-encoded imaging code to remain close to $E_a(x')$, and its auxiliary segmentation prediction to follow the pixel annotations of $x$. After swapping back to the original imaging code, the cycle reconstruction $\hat{x}_{\mathrm{cyc}}$ is constrained to match $x$.

After pretraining, we select a fixed reference $r$ from the observed imaging codes $a_i = E_a(x_i)$ of the primary source training images. For ultrasound tasks, $r$ is chosen as the code minimizing the weighted sum of distances to the remaining observed codes,
\begin{equation}
j^\star = \arg\min_j \sum_i \rho_i \|a_j - a_i\|_2, \qquad r = a_{j^\star},
\end{equation}
where $\rho_i$ assigns equal total weight to groups formed by patient in CAMUS and by exact image content in BUS-BRA and DDTI. For RGB salient object detection, we select the observed code closest to the mean imaging code of the primary source training set. The pretrained decoder $D_{\psi_0}$ and fixed reference $r$ define the initial corrector,
\begin{equation}
G_0(x) = D_{\psi_0}\!\left(E_s(x), r\right),
\end{equation}
and $r$ remains fixed during subsequent training and inference.

\subsection{Adaptive Multi-Expert Collaborative Calibration}
\label{sec:multi-expert-calibration}

The fixed imaging reference guides the generation of a candidate
image, but the amount of correction can vary across inputs. We
initialize the decoder parameters $\psi$ from the pretrained
parameters $\psi_0$ and keep both encoders and the reference $r$
fixed. A two-layer MLP $h_\phi$ predicts a blending weight
$\alpha(x)$ from the imaging code and the globally pooled spatial
features at scale $\ell$.
\begin{equation}
\begin{aligned}
\alpha(x)
&= \sigma\!\left(h_\phi\!\left(
   [E_a(x), \operatorname{GAP}(E_s^{(\ell)}(x))]
   \right)\right),\\
G(x)
&= x + \alpha(x)\bigl(D_\psi(E_s(x),r)-x\bigr).
\end{aligned}
\end{equation}
Here, $\sigma$ is the sigmoid function and $\operatorname{GAP}$
denotes global average pooling. The gate controls how much of the
decoder's adjustment is applied to the original image. Since the
blending weight depends only on the input, all experts receive
the same corrected image before their respective preprocessing.

A change in edge sharpness or local contrast may affect different
experts differently. We therefore select
$K$ frozen representative experts with distinct architectures for
each task and evaluate their predictions before and after
correction against the same pixel annotations. We calibrate ICE
using source images and their perturbed views. Only the shared parameters
$\theta=(\psi,\phi)$ are updated, while the experts' weights and
normalization statistics remain fixed.

For an input view $v$ with annotation $y$, expert $k$ uses its
original preprocessing to predict from both the uncorrected
input $v$ and the corrected image $G(v)$. Let $t_k(\cdot,y)$
denote the sum of cross-entropy and soft Dice losses. The
objective associated with expert $k$ is
\begin{equation}
\begin{aligned}
\mathcal{L}_k(v,y)
={}& t_k(G(v),y)\\
&+ \lambda_h\bigl[t_k(G(v),y)-t_k(v,y)\bigr]_+\\
&+ \lambda_c\,\mathcal{L}_{\mathrm{img}}\bigl(G(v),v\bigr).
\end{aligned}
\end{equation}
Here, $[z]_+=\max(z,0)$ and $t_k(v,y)$ is detached from
backpropagation. The hinge term penalizes an increase in task loss
relative to the uncorrected input. The image preservation term
constrains changes in edges and intensities within the valid
region $\Omega$.
\begin{equation}
\begin{aligned}
\mathcal{L}_{\mathrm{img}}(u,v)
={}& \|S(u)-S(v)\|_{1,\Omega}\\
&+ \beta\|u-v\|_{1,\Omega}.
\end{aligned}
\end{equation}
Here, $S(\cdot)$ denotes the Sobel edge magnitude and
$\|\cdot\|_{1,\Omega}$ denotes the mean absolute difference over
the unpadded image region $\Omega$.

Each expert evaluates the correction independently, but all
objectives update the same parameters. A direction that reduces
one expert's loss may increase another's. Let
$g_k=\nabla_\theta\overline{\mathcal{L}}_k$ denote the accumulated
gradient of expert $k$'s objective over the same effective batch.
We use the multiple gradient descent algorithm
(MGDA)~\cite{sener2018multitask} to find the minimum-norm convex
combination of these gradients in the shared parameter space,
\begin{equation}
\begin{aligned}
\mathbf{w}^\star
&= \arg\min_{\mathbf{w}\in\Delta_K}
   \left\|\sum_{k=1}^{K}w_k g_k\right\|_2^2,\\
g^\star
&= \sum_{k=1}^{K}w_k^\star g_k,
\end{aligned}
\end{equation}
where $\Delta_K=\{\mathbf{w}\mid w_k\geq0,\
\sum_{k=1}^{K}w_k=1\}$. The gradients are combined without
normalizing them individually. When $g^\star\neq0$, $-g^\star$
is a first-order descent direction for each expert's objective
on the current batch. Task gradients backpropagate through the
frozen experts to the corrected image, and the resulting gradient
$g^\star$ is used by AdamW to update the decoder and gate.

For a video expert, ICE corrects each frame independently.
The expert processes the corrected clip in its original temporal
order, and the task loss is computed only on the sampled annotated
frame. At inference, each test image or video frame is corrected
once, without calling the representative experts or performing
target-domain optimization. For a held-out expert $f_m$ on the
same task, the corrected image
$\tilde{x}=G(x)$ enters its original preprocessing pipeline $p_m$,
yielding $\hat{y}_m=f_m(p_m(\tilde{x}))$. Thus, a single corrector
provides unified input-level correction for multiple segmentation
experts on the same task without modifying their weights or
preprocessing pipelines.

\suppressfloats[t]
\begin{table}[t]
\caption{ICE Training Domains and External Test Cohorts}
\label{tab:ice-data}
\centering
\fontsize{7}{8.4}\selectfont
\setlength{\tabcolsep}{3pt}
\renewcommand{\arraystretch}{1.13}
\begin{tabularx}{\columnwidth}{@{}%
    >{\raggedright\arraybackslash}p{0.14\columnwidth}
    >{\raggedright\arraybackslash}p{0.29\columnwidth}
    >{\raggedright\arraybackslash}X@{}}
\hline
\textbf{Task} & \textbf{ICE sources}\newline (primary first) & \textbf{External cohorts} \\
\hline
Cardiac &
CAMUS~\cite{leclerc2019camus} (700)\newline Cardiac R~\cite{yang2023graphecho} (460) &
EchoNet~\cite{ouyang2020echonet} (2,552), Cardiac G (735),
EchoNet-Pediatric~\cite{reddy2023pediatric} (530), Cardiac$_{\mathrm{p}1}$~(203) \\[2pt]
Breast &
BUS-BRA~\cite{gomezflores2024busbra} (1,501)\newline BUSIS~\cite{xian2018busis} (450) &
BUSI lesions~\cite{aldhabyani2020busi} (647), UDIAT~\cite{yap2018udiat} (163),
Breast$_1$~\cite{zenodo21806452} (503),
Breast$_2$~\cite{zenodo21806452} (730) \\[2pt]
Thyroid &
DDTI~\cite{pedraza2015ddti} (320)\newline Thyroid$_1$~\cite{zenodo21806452} (217) &
TN3K~\cite{gong2023tn3k} (3,493), Thyroid$_2$~\cite{zenodo21806452} (1,520) \\[2pt]
SOD &
DUTS-TR~\cite{wang2017duts} (9,488)\newline PASCAL-S~\cite{li2014pascal} (765) &
ECSSD~\cite{shi2016ecssd} (1,000), DUT-OMRON~\cite{yang2013dut} (5,168), HKU-IS~\cite{li2015hku} (4,447), DUTS-TE~\cite{wang2017duts} (5,018) \\
\hline
\end{tabularx}
\end{table}

\begin{table}[!b]
\caption{Frozen Expert Training and Weight Sources}
\label{tab:ice-experts}
\centering
\fontsize{7}{8.4}\selectfont
\setlength{\tabcolsep}{5pt}
\renewcommand{\arraystretch}{1.12}
\begin{tabularx}{\columnwidth}{@{}%
    >{\raggedright\arraybackslash}X
    >{\raggedright\arraybackslash}X@{}}
\hline
\textbf{Cardiac} & \textbf{Breast} \\
\hline
\textit{Static, local (CAMUS)}\newline
UNet$^{*}$~\cite{ronneberger2015unet}, AttUNet~\cite{oktay2018attention},
SwinUNet~\cite{cao2023swinunet}, MISSFormer~\cite{huang2023missformer},
VMUNet$^{*}$~\cite{ruan2024vmunet}, CMUNeXt~\cite{tang2024cmunext},
H-VMUNet~\cite{wu2025hvm}\newline
30,000 steps; LR $3\times10^{-4}$ &
\textit{Local (BUS-BRA)}\newline
UNet$^{*}$~\cite{ronneberger2015unet}, AttUNet~\cite{oktay2018attention},
UNext$^{*}$~\cite{valanarasu2022unext}, SwinUNet$^{*}$~\cite{cao2023swinunet},
MISSFormer~\cite{huang2023missformer}, CMUNeXt~\cite{tang2024cmunext},
VMUNet~\cite{ruan2024vmunet}, UKAN~\cite{li2024ukan}\newline
200 epochs; LR $10^{-3}$ \\[3pt]
\textit{Video}\newline
MemSAM$^{*}$~\cite{deng2024memsam}, GDKVM~\cite{wang2025gdkvm},
OSA~\cite{wang2026osa}\newline
Local (CAMUS), following the original papers\newline
E\textsuperscript{3}SAM2~\cite{zheng2026e3sam2}: author release &
\textit{U-Bench release (BUS-BRA)}~\cite{tang2025ubench}\newline
TransFuse~\cite{zhang2021transfuse}, UCTransNet~\cite{wang2022uctransnet},
CMU-Net~\cite{tang2023cmunet}, H2Former~\cite{he2023h2former},
MBSNet~\cite{jin2023mbsnet}, EMCAD~\cite{rahman2024emcad},
ESKNet~\cite{chen2024esknet}, EViT-UNet~\cite{li2025evitunet},
MobileUViT~\cite{tang2025mobileuvit}, RWKV-UNet~\cite{jiang2025rwkvunet},
CFFormer~\cite{li2026cfformer} \\[3pt]
\hline
\textbf{Thyroid} & \textbf{SOD} \\
\hline
\textit{Local (DDTI)}\newline
UNet$^{*}$~\cite{ronneberger2015unet}, UNext~\cite{valanarasu2022unext},
SwinUNet$^{*}$~\cite{cao2023swinunet}, MISSFormer~\cite{huang2023missformer},
H2Former~\cite{he2023h2former}, VMUNet$^{*}$~\cite{ruan2024vmunet},
UKAN~\cite{li2024ukan}, EMCAD~\cite{rahman2024emcad},
MobileUViT~\cite{tang2025mobileuvit}, LGFFM~\cite{luo2026lgffm}\newline
150 epochs; LR $3\times10^{-4}$\newline
LGFFM: LR $10^{-4}$ &
\textit{Author releases (DUTS-TR)}\newline
BASNet~\cite{qin2019basnet}, U2Net~\cite{qin2020u2net},
VST-RGB$^{*}$~\cite{liu2021vst}, HVPNet~\cite{liu2021hvp},
SAMNet~\cite{liu2021samnet}, ICON-R$^{*}$~\cite{zhuge2022icon},
EDN-Lite~\cite{wu2022edn}, Samba-RGB$^{*}$~\cite{he2025samba},
SDNet and SDNet-A~\cite{su2025sdnet}, UGRAN-R~\cite{yuan2025ugran} \\
\hline
\end{tabularx}
\par\smallskip
\parbox{\columnwidth}{\ICETableNoteFont\raggedright $^{*}$ Representative expert for ICE calibration.
Locally trained static experts use AdamW~\cite{loshchilov2019adamw} with an effective batch size of 8.
LR denotes the base learning rate.}
\end{table}

\section{Experiments}
\label{sec:experiments}

\subsection{Experimental Setup}
\label{sec:experimental-setup}

\begin{table*}[p]
\setlength{\abovecaptionskip}{1pt}
\begingroup
\caption{Cardiac Static Segmentation}
\label{tab:cardiac-static}
\fontsize{8.2}{10.6}\selectfont
\setlength{\tabcolsep}{2.1pt}
\renewcommand{\arraystretch}{0.98}
\setlength{\aboverulesep}{0.65pt}
\setlength{\belowrulesep}{0.65pt}
\noindent\resizebox{\linewidth}{!}{%
\begin{tabular}{@{}l@{\hspace{4.5pt}}r@{\hspace{5.4pt}}c@{\hspace{4.6pt}}r@{\hspace{5.4pt}}c@{\hspace{4.6pt}}r@{\hspace{5.4pt}}c@{\hspace{4.6pt}}r@{\hspace{5.4pt}}c@{\hspace{4.6pt}}r@{\hspace{5.4pt}}c@{\hspace{4.6pt}}r@{\hspace{5.4pt}}c@{\hspace{6.0pt}}c@{}}
\toprule
 & \multicolumn{4}{c}{\textbf{Source domains}} & \multicolumn{8}{c}{\textbf{External domains}} & \textbf{External mean Dice} \\
\cmidrule(lr){2-5}\cmidrule(lr){6-13}\cmidrule(lr){14-14}
 & \multicolumn{2}{c}{\textbf{CAMUS}} & \multicolumn{2}{c}{\textbf{R\textsuperscript{*}}} & \multicolumn{2}{c}{\textbf{EchoNet}} & \multicolumn{2}{c}{\textbf{Cardiac G}} & \multicolumn{2}{c}{\textbf{EchoNet-Pediatric}} & \multicolumn{2}{c}{\textbf{Cardiac$_{\mathrm{p}1}$}} & \ICEPairKey \\
\cmidrule(lr){2-3}\cmidrule(lr){4-5}\cmidrule(lr){6-7}\cmidrule(lr){8-9}\cmidrule(lr){10-11}\cmidrule(lr){12-13}
\textbf{Expert} & \textbf{Raw} & \textbf{+ICE} & \textbf{Raw} & \textbf{+ICE} & \textbf{Raw} & \textbf{+ICE} & \textbf{Raw} & \textbf{+ICE} & \textbf{Raw} & \textbf{+ICE} & \textbf{Raw} & \textbf{+ICE} & \ICEPairAxis \\
\midrule
UNet$^{\dagger}$\ICEModelCite{ronneberger2015unet} & 93.37 & \icescore{93.41}{+0.04} & 42.54 & \icescore{87.42}{+44.88} & 61.94 & \icescore{85.77}{+23.83} & 56.61 & \icescore{86.34}{+29.74} & 72.17 & \icescore{82.26}{+10.10} & 82.66 & \icescore{88.43}{+5.76} & \ICEExpertPair{68.3434}{85.7011} \\
AttUNet\ICEModelCite{oktay2018attention} & 93.32 & \icescore{93.31}{-0.02} & 33.00 & \icescore{87.03}{+54.02} & 62.26 & \icescore{85.02}{+22.76} & 47.24 & \icescore{86.03}{+38.79} & 73.14 & \icescore{84.18}{+11.04} & 72.24 & \icescore{88.35}{+16.11} & \ICEExpertPair{63.7176}{85.8937} \\
SwinUNet\ICEModelCite{cao2023swinunet} & 92.76 & \icescore{92.70}{-0.06} & 44.48 & \icescore{81.01}{+36.54} & 87.56 & \icescore{88.64}{+1.08} & 63.60 & \icescore{83.41}{+19.81} & 82.06 & \icescore{84.51}{+2.44} & 86.12 & \icescore{88.41}{+2.29} & \ICEExpertPair{79.8358}{86.2403} \\
MISSFormer\ICEModelCite{huang2023missformer} & 93.33 & \icescore{93.25}{-0.08} & 42.75 & \icescore{86.54}{+43.79} & 88.01 & \icescore{89.08}{+1.08} & 66.83 & \icescore{85.62}{+18.79} & 83.64 & \icescore{85.60}{+1.96} & 88.55 & \icescore{88.83}{+0.28} & \ICEExpertPair{81.7563}{87.2836} \\
VMUNet$^{\dagger}$\ICEModelCite{ruan2024vmunet} & 93.48 & \icescore{93.48}{0.00} & 62.21 & \icescore{87.75}{+25.54} & 85.12 & \icescore{88.31}{+3.19} & 74.71 & \icescore{86.43}{+11.72} & 83.72 & \icescore{85.72}{+2.00} & 85.60 & \icescore{88.72}{+3.12} & \ICEExpertPair{82.2879}{87.2944} \\
CMUNeXt\ICEModelCite{tang2024cmunext} & 93.29 & \icescore{93.17}{-0.12} & 32.97 & \icescore{83.59}{+50.62} & 77.56 & \icescore{87.09}{+9.53} & 56.76 & \icescore{85.02}{+28.26} & 73.91 & \icescore{83.13}{+9.23} & 83.88 & \icescore{88.38}{+4.50} & \ICEExpertPair{73.0285}{85.9062} \\
H-VMUNet\ICEModelCite{wu2025hvm} & 92.54 & \icescore{92.50}{-0.05} & 33.53 & \icescore{82.75}{+49.22} & 79.34 & \icescore{84.35}{+5.01} & 51.71 & \icescore{83.63}{+31.92} & 80.62 & \icescore{84.88}{+4.26} & 83.67 & \icescore{88.24}{+4.57} & \ICEExpertPair{73.8364}{85.2755} \\
\midrule
\textbf{Mean} & \multicolumn{2}{c}{\ICEDicePair{93.05}{92.98}} & \multicolumn{2}{c}{\ICEDicePair{37.35}{84.18}} & \multicolumn{2}{c}{\ICEDicePair{78.95}{86.84}} & \multicolumn{2}{c}{\ICEDicePair{57.23}{84.74}} & \multicolumn{2}{c}{\ICEDicePair{78.67}{84.46}} & \multicolumn{2}{c}{\ICEDicePair{82.89}{88.44}} & \ICEOverall{74.43}{86.12} \\
\bottomrule
\end{tabular}%
}
\par\smallskip\ICETableNoteFont\raggedright\noindent
Dice (\%); subscripts: gain (pp). Plots use a 40--100 Dice scale. Right: mean over external cohorts. Bottom: mean over the five held-out experts.
\textsuperscript{*}R was used to train ICE, but not the cardiac experts.
$^{\dagger}$Calibration expert.
\par\endgroup\par\vspace{1.5pt}
\noindent
\begin{minipage}[t]{\columnwidth}
\caption{Cardiac Video Segmentation}
\label{tab:cardiac-video}
\fontsize{8.2}{10.6}\selectfont
\setlength{\tabcolsep}{.9pt}
\renewcommand{\arraystretch}{0.98}
\setlength{\aboverulesep}{0.65pt}
\setlength{\belowrulesep}{0.65pt}
\noindent\resizebox{\linewidth}{!}{%
\begin{tabular}{@{}l@{\hspace{2.3pt}}r@{\hspace{3.8pt}}c@{\hspace{3.0pt}}r@{\hspace{3.8pt}}c@{\hspace{3.0pt}}r@{\hspace{3.8pt}}c@{\hspace{3.0pt}}r@{\hspace{3.8pt}}c@{}}
\toprule
 & \multicolumn{4}{c}{\textbf{Source domains}} & \multicolumn{4}{c}{\textbf{External domains}} \\
\cmidrule(lr){2-5}\cmidrule(lr){6-9}
 & \multicolumn{2}{c}{\textbf{CAMUS}} & \multicolumn{2}{c}{\textbf{R\textsuperscript{*}}} & \multicolumn{2}{c}{\textbf{EchoNet}} & \multicolumn{2}{c}{\textbf{Cardiac G}} \\
\cmidrule(lr){2-3}\cmidrule(lr){4-5}\cmidrule(lr){6-7}\cmidrule(lr){8-9}
\textbf{Expert} & \textbf{Raw} & \textbf{+ICE} & \textbf{Raw} & \textbf{+ICE} & \textbf{Raw} & \textbf{+ICE} & \textbf{Raw} & \textbf{+ICE} \\
\midrule
MemSAM$^{\dagger}$\ICEModelCite{deng2024memsam} & 93.11 & \icescore{93.93}{+0.82} & 29.24 & \icescore{86.55}{+57.31} & 70.45 & \icescore{74.13}{+3.68} & 44.46 & \icescore{84.87}{+40.41} \\
GDKVM\ICEModelCite{wang2025gdkvm} & 93.33 & \icescore{93.72}{+0.39} & 60.53 & \icescore{85.18}{+24.65} & 87.32 & \icescore{87.80}{+0.49} & 74.39 & \icescore{84.22}{+9.83} \\
E\textsuperscript{3}SAM2\ICEModelCite{zheng2026e3sam2} & 93.11 & \icescore{93.28}{+0.17} & 53.82 & \icescore{83.30}{+29.49} & 84.64 & \icescore{84.66}{+0.02} & 67.60 & \icescore{83.58}{+15.99} \\
OSA\ICEModelCite{wang2026osa} & 93.26 & \icescore{93.55}{+0.28} & 54.28 & \icescore{86.50}{+32.22} & 87.82 & \icescore{88.45}{+0.63} & 72.82 & \icescore{85.40}{+12.58} \\
\bottomrule
\end{tabular}%
}
\par\smallskip\ICETableNoteFont\raggedright\noindent
Dice (\%); subscripts give changes from Raw in percentage points.
\textsuperscript{*}R excluded from expert training.
$^{\dagger}$Calibration expert.
\end{minipage}%
\hfill
\begin{minipage}[t]{\columnwidth}
\caption{Thyroid Nodule Segmentation}
\label{tab:thyroid-results}
\fontsize{8.2}{10.6}\selectfont
\setlength{\tabcolsep}{.9pt}
\renewcommand{\arraystretch}{0.98}
\setlength{\aboverulesep}{0.65pt}
\setlength{\belowrulesep}{0.65pt}
\noindent\resizebox{\linewidth}{!}{%
\begin{tabular}{@{}l@{\hspace{2.3pt}}r@{\hspace{3.8pt}}c@{\hspace{3.0pt}}r@{\hspace{3.8pt}}c@{\hspace{3.0pt}}r@{\hspace{3.8pt}}c@{\hspace{3.0pt}}r@{\hspace{3.8pt}}c@{}}
\toprule
 & \multicolumn{4}{c}{\textbf{Source domains}} & \multicolumn{4}{c}{\textbf{External domains}} \\
\cmidrule(lr){2-5}\cmidrule(lr){6-9}
 & \multicolumn{2}{c}{\textbf{DDTI}} & \multicolumn{2}{c}{\textbf{Thyroid$_1^{*}$}} & \multicolumn{2}{c}{\textbf{TN3K}} & \multicolumn{2}{c}{\textbf{Thyroid$_2$}} \\
\cmidrule(lr){2-3}\cmidrule(lr){4-5}\cmidrule(lr){6-7}\cmidrule(lr){8-9}
\textbf{Expert} & \textbf{Raw} & \textbf{+ICE} & \textbf{Raw} & \textbf{+ICE} & \textbf{Raw} & \textbf{+ICE} & \textbf{Raw} & \textbf{+ICE} \\
\midrule
UNext\ICEModelCite{valanarasu2022unext} & 71.66 & \icescore{76.43}{+4.78} & 37.49 & \icescore{64.13}{+26.64} & 35.39 & \icescore{63.02}{+27.63} & 29.35 & \icescore{53.64}{+24.29} \\
MISSFormer\ICEModelCite{huang2023missformer} & 74.19 & \icescore{76.60}{+2.41} & 44.37 & \icescore{65.52}{+21.15} & 31.86 & \icescore{58.49}{+26.63} & 47.74 & \icescore{56.66}{+8.93} \\
H2Former\ICEModelCite{he2023h2former} & 74.52 & \icescore{76.37}{+1.84} & 49.55 & \icescore{58.53}{+8.98} & 37.50 & \icescore{57.29}{+19.79} & 33.59 & \icescore{51.11}{+17.52} \\
UKAN\ICEModelCite{li2024ukan} & 71.93 & \icescore{77.03}{+5.10} & 45.70 & \icescore{65.37}{+19.67} & 41.96 & \icescore{62.25}{+20.29} & 32.54 & \icescore{55.70}{+23.16} \\
EMCAD\ICEModelCite{rahman2024emcad} & 64.72 & \icescore{77.00}{+12.27} & 33.39 & \icescore{61.44}{+28.05} & 29.62 & \icescore{55.58}{+25.95} & 31.73 & \icescore{51.52}{+19.79} \\
MobileUViT\ICEModelCite{tang2025mobileuvit} & 67.32 & \icescore{77.06}{+9.74} & 44.98 & \icescore{65.57}{+20.59} & 35.74 & \icescore{64.97}{+29.23} & 31.00 & \icescore{53.46}{+22.45} \\
LGFFM\ICEModelCite{luo2026lgffm} & 78.44 & \icescore{77.10}{-1.33} & 60.81 & \icescore{65.93}{+5.12} & 51.07 & \icescore{64.22}{+13.15} & 50.54 & \icescore{56.48}{+5.94} \\
\midrule
\textbf{Mean} & 71.82 & \icescore{76.80}{+4.97} & 45.18 & \icescore{63.78}{+18.60} & 37.59 & \icescore{60.83}{+23.24} & 36.64 & \icescore{54.08}{+17.44} \\
\bottomrule
\end{tabular}%
}
\par\smallskip\ICETableNoteFont\raggedright\noindent
Dice (\%); subscripts: gain (pp).
\textsuperscript{*}Thyroid$_1$ excluded from expert training.
\end{minipage}\par\par\vspace{1.5pt}
\begingroup
\caption{Breast Lesion Segmentation}
\label{tab:breast-results}
\fontsize{7.5}{9.5}\selectfont
\setlength{\tabcolsep}{1.0pt}
\renewcommand{\arraystretch}{0.98}
\setlength{\aboverulesep}{0.65pt}
\setlength{\belowrulesep}{0.65pt}
\noindent\resizebox{\linewidth}{!}{%
\begin{tabular}{@{}l@{\hspace{4.1pt}}r@{\hspace{4.8pt}}c@{\hspace{4.5pt}}r@{\hspace{4.8pt}}c@{\hspace{4.5pt}}r@{\hspace{4.8pt}}c@{\hspace{4.5pt}}r@{\hspace{4.8pt}}c@{\hspace{4.5pt}}r@{\hspace{4.8pt}}c@{\hspace{4.5pt}}r@{\hspace{4.8pt}}c@{\hspace{6.0pt}}c@{}}
\toprule
 & \multicolumn{4}{c}{\textbf{Source domains}} & \multicolumn{8}{c}{\textbf{External domains}} & \textbf{External range} \\
\cmidrule(lr){2-5}\cmidrule(lr){6-13}\cmidrule(lr){14-14}
 & \multicolumn{2}{c}{\textbf{BUS-BRA}} & \multicolumn{2}{c}{\textbf{BUSIS\textsuperscript{*}}} & \multicolumn{2}{c}{\textbf{BUSI lesions}} & \multicolumn{2}{c}{\textbf{UDIAT}} & \multicolumn{2}{c}{\textbf{Breast$_1$}} & \multicolumn{2}{c}{\textbf{Breast$_2$}} & \ICERangeKey \\
\cmidrule(lr){2-3}\cmidrule(lr){4-5}\cmidrule(lr){6-7}\cmidrule(lr){8-9}\cmidrule(lr){10-11}\cmidrule(lr){12-13}
\textbf{Expert} & \textbf{Raw} & \textbf{+ICE} & \textbf{Raw} & \textbf{+ICE} & \textbf{Raw} & \textbf{+ICE} & \textbf{Raw} & \textbf{+ICE} & \textbf{Raw} & \textbf{+ICE} & \textbf{Raw} & \textbf{+ICE} & \ICERangeAxis \\
\midrule
AttUNet\ICEModelCite{oktay2018attention} & 90.62 & \icescore{90.12}{-0.49} & 89.02 & \icescore{93.33}{+4.31} & 67.97 & \icescore{72.20}{+4.23} & 73.00 & \icescore{77.36}{+4.36} & 82.41 & \icescore{84.58}{+2.17} & 75.89 & \icescore{79.10}{+3.21} & \ICERangePlot{67.97062}{82.40878}{72.20322}{84.57866} \\
TransFuse\ICEModelCite{zhang2021transfuse} & 90.36 & \icescore{90.47}{+0.11} & 90.02 & \icescore{93.36}{+3.35} & 69.06 & \icescore{72.75}{+3.69} & 71.54 & \icescore{75.89}{+4.35} & 84.03 & \icescore{85.03}{+1.01} & 70.68 & \icescore{78.77}{+8.08} & \ICERangePlot{69.06141}{84.02950}{72.75143}{85.03476} \\
UCTransNet\ICEModelCite{wang2022uctransnet} & 90.00 & \icescore{90.00}{+0.00} & 86.59 & \icescore{93.38}{+6.79} & 59.27 & \icescore{71.61}{+12.33} & 70.54 & \icescore{75.81}{+5.26} & 83.67 & \icescore{85.17}{+1.50} & 71.24 & \icescore{77.72}{+6.49} & \ICERangePlot{59.27404}{83.67138}{71.60875}{85.16879} \\
CMU-Net\ICEModelCite{tang2023cmunet} & 91.19 & \icescore{90.16}{-1.04} & 89.63 & \icescore{93.52}{+3.89} & 65.65 & \icescore{73.09}{+7.44} & 73.83 & \icescore{75.83}{+2.00} & 82.44 & \icescore{84.81}{+2.37} & 49.42 & \icescore{78.89}{+29.46} & \ICERangePlot{49.42288}{82.44351}{73.08501}{84.80894} \\
H2Former\ICEModelCite{he2023h2former} & 89.97 & \icescore{90.36}{+0.39} & 90.10 & \icescore{93.34}{+3.24} & 68.21 & \icescore{73.61}{+5.40} & 70.59 & \icescore{77.35}{+6.76} & 83.20 & \icescore{84.79}{+1.59} & 70.04 & \icescore{79.78}{+9.74} & \ICERangePlot{68.20579}{83.20072}{73.60651}{84.79285} \\
MBSNet\ICEModelCite{jin2023mbsnet} & 90.35 & \icescore{90.27}{-0.07} & 86.88 & \icescore{93.37}{+6.49} & 64.95 & \icescore{72.39}{+7.44} & 66.66 & \icescore{76.06}{+9.40} & 84.27 & \icescore{85.06}{+0.79} & 64.85 & \icescore{79.42}{+14.57} & \ICERangePlot{64.85137}{84.27048}{72.39358}{85.06464} \\
MISSFormer\ICEModelCite{huang2023missformer} & 89.27 & \icescore{90.06}{+0.79} & 90.33 & \icescore{93.51}{+3.17} & 69.80 & \icescore{72.56}{+2.76} & 76.88 & \icescore{77.42}{+0.54} & 81.91 & \icescore{84.26}{+2.34} & 76.40 & \icescore{79.88}{+3.48} & \ICERangePlot{69.79806}{81.91157}{72.56050}{84.25543} \\
CMUNeXt\ICEModelCite{tang2024cmunext} & 89.18 & \icescore{90.03}{+0.85} & 88.91 & \icescore{92.67}{+3.75} & 68.34 & \icescore{71.84}{+3.51} & 73.76 & \icescore{77.23}{+3.47} & 80.43 & \icescore{84.48}{+4.05} & 75.81 & \icescore{79.50}{+3.69} & \ICERangePlot{68.33569}{80.42677}{71.84396}{84.47935} \\
EMCAD\ICEModelCite{rahman2024emcad} & 89.14 & \icescore{90.16}{+1.01} & 91.60 & \icescore{93.29}{+1.69} & 72.09 & \icescore{72.22}{+0.13} & 78.41 & \icescore{77.02}{-1.40} & 84.05 & \icescore{84.80}{+0.75} & 72.99 & \icescore{79.18}{+6.19} & \ICERangePlot{72.08762}{84.04663}{72.21668}{84.80017} \\
ESKNet\ICEModelCite{chen2024esknet} & 90.57 & \icescore{90.39}{-0.18} & 89.44 & \icescore{93.42}{+3.98} & 69.21 & \icescore{73.20}{+3.99} & 68.79 & \icescore{76.89}{+8.10} & 83.97 & \icescore{85.02}{+1.05} & 59.41 & \icescore{79.61}{+20.20} & \ICERangePlot{59.41123}{83.96889}{73.20191}{85.01959} \\
UKAN\ICEModelCite{li2024ukan} & 79.67 & \icescore{90.26}{+10.59} & 85.59 & \icescore{93.54}{+7.94} & 61.78 & \icescore{72.72}{+10.95} & 54.64 & \icescore{76.45}{+21.82} & 71.66 & \icescore{84.18}{+12.52} & 57.42 & \icescore{79.36}{+21.94} & \ICERangePlot{54.63714}{71.66118}{72.72176}{84.18010} \\
VMUNet\ICEModelCite{ruan2024vmunet} & 89.13 & \icescore{90.36}{+1.23} & 91.56 & \icescore{93.50}{+1.94} & 69.68 & \icescore{72.88}{+3.20} & 76.21 & \icescore{76.93}{+0.72} & 82.80 & \icescore{84.36}{+1.56} & 77.79 & \icescore{79.77}{+1.98} & \ICERangePlot{69.67785}{82.79673}{72.87512}{84.35728} \\
EViT-UNet\ICEModelCite{li2025evitunet} & 90.55 & \icescore{89.97}{-0.58} & 89.43 & \icescore{93.38}{+3.94} & 70.51 & \icescore{71.97}{+1.46} & 69.37 & \icescore{75.90}{+6.53} & 84.71 & \icescore{84.08}{-0.63} & 72.67 & \icescore{78.84}{+6.17} & \ICERangePlot{69.37296}{84.70643}{71.96975}{84.07995} \\
MobileUViT\ICEModelCite{tang2025mobileuvit} & 89.98 & \icescore{90.21}{+0.23} & 90.57 & \icescore{93.44}{+2.87} & 67.81 & \icescore{73.01}{+5.20} & 66.32 & \icescore{76.22}{+9.90} & 83.95 & \icescore{84.85}{+0.90} & 64.44 & \icescore{79.51}{+15.07} & \ICERangePlot{64.43880}{83.95119}{73.00788}{84.85490} \\
RWKV-UNet\ICEModelCite{jiang2025rwkvunet} & 91.48 & \icescore{90.35}{-1.13} & 90.94 & \icescore{93.53}{+2.60} & 68.93 & \icescore{73.44}{+4.51} & 75.36 & \icescore{78.05}{+2.69} & 84.48 & \icescore{84.89}{+0.41} & 76.78 & \icescore{79.84}{+3.06} & \ICERangePlot{68.92753}{84.48258}{73.43755}{84.88873} \\
CFFormer\ICEModelCite{li2026cfformer} & 88.69 & \icescore{90.44}{+1.75} & 86.59 & \icescore{93.54}{+6.96} & 63.42 & \icescore{70.12}{+6.69} & 69.13 & \icescore{73.75}{+4.62} & 82.38 & \icescore{85.09}{+2.71} & 69.23 & \icescore{79.01}{+9.78} & \ICERangePlot{63.42406}{82.37521}{70.11636}{85.08633} \\
\midrule
\textbf{Mean} & 89.38 & \icescore{90.23}{+0.84} & 89.20 & \icescore{93.38}{+4.18} & 67.29 & \icescore{72.47}{+5.18} & 70.94 & \icescore{76.51}{+5.57} & 82.52 & \icescore{84.72}{+2.19} & 69.07 & \icescore{79.26}{+10.19} & \\
\bottomrule
\end{tabular}%
}
\par\smallskip\ICETableNoteFont\raggedright\noindent
Dice (\%); subscripts: gain (pp). Right: min--max over the four external datasets.
\textsuperscript{*}BUSIS excluded from expert training.
\par\endgroup\par\vspace{1.5pt}
\begingroup
\caption{Salient Object Detection}
\label{tab:sod-results}
\fontsize{8.7}{11.5}\selectfont
\renewcommand{\icescore}[2]{#1\raisebox{-1.05pt}{\fontsize{6.5}{7.2}\selectfont\ensuremath{#2}}}
\setlength{\tabcolsep}{1.03pt}
\renewcommand{\arraystretch}{0.98}
\setlength{\aboverulesep}{0.65pt}
\setlength{\belowrulesep}{0.65pt}
\noindent\resizebox{\linewidth}{!}{%
\begin{tabular}{@{}l@{\hspace{5.0pt}}r@{\hspace{6.0pt}}c@{\hspace{6.8pt}}r@{\hspace{6.0pt}}c@{\hspace{6.8pt}}r@{\hspace{6.0pt}}c@{\hspace{6.8pt}}r@{\hspace{6.0pt}}c@{\hspace{6.8pt}}r@{\hspace{6.0pt}}c@{\hspace{6.8pt}}r@{\hspace{6.0pt}}c@{\hspace{6.0pt}}c@{}}
\toprule
 & \multicolumn{4}{c}{\textbf{Source domains}} & \multicolumn{8}{c}{\textbf{External domains}} & \textbf{External mean} \\
\cmidrule(lr){2-5}\cmidrule(lr){6-13}\cmidrule(lr){14-14}
 & \multicolumn{2}{c}{\textbf{DUTS-TR}} & \multicolumn{2}{c}{\textbf{PASCAL-S\textsuperscript{*}}} & \multicolumn{2}{c}{\textbf{ECSSD}} & \multicolumn{2}{c}{\textbf{DUT-OMRON}} & \multicolumn{2}{c}{\textbf{HKU-IS}} & \multicolumn{2}{c}{\textbf{DUTS-TE}} & \textbf{Gain (pp)} \\
\cmidrule(lr){2-3}\cmidrule(lr){4-5}\cmidrule(lr){6-7}\cmidrule(lr){8-9}\cmidrule(lr){10-11}\cmidrule(lr){12-13}
\textbf{Expert} & \textbf{Raw} & \textbf{+ICE} & \textbf{Raw} & \textbf{+ICE} & \textbf{Raw} & \textbf{+ICE} & \textbf{Raw} & \textbf{+ICE} & \textbf{Raw} & \textbf{+ICE} & \textbf{Raw} & \textbf{+ICE} & \ICEGainAxis \\
\midrule
BASNet\ICEModelCite{qin2019basnet} & 99.22 & \icescore{98.59}{-0.64} & 85.66 & \icescore{88.71}{+3.05} & 93.11 & \icescore{93.70}{+0.59} & 77.91 & \icescore{79.27}{+1.35} & 91.91 & \icescore{92.47}{+0.56} & 83.86 & \icescore{85.22}{+1.35} & \ICEGainBar{0.962912}{+0.96} \\
U2Net\ICEModelCite{qin2020u2net} & 99.17 & \icescore{97.90}{-1.27} & 86.12 & \icescore{88.37}{+2.25} & 94.09 & \icescore{93.99}{-0.10} & 79.28 & \icescore{79.84}{+0.56} & 92.38 & \icescore{92.79}{+0.41} & 84.84 & \icescore{85.57}{+0.73} & \ICEGainBar{0.397831}{+0.40} \\
HVPNet\ICEModelCite{liu2021hvp} & 96.79 & \icescore{96.44}{-0.35} & 83.98 & \icescore{86.97}{+2.99} & 91.18 & \icescore{92.46}{+1.27} & 77.32 & \icescore{78.70}{+1.38} & 90.24 & \icescore{91.13}{+0.89} & 81.47 & \icescore{83.77}{+2.30} & \ICEGainBar{1.461208}{+1.46} \\
SAMNet\ICEModelCite{liu2021samnet} & 97.10 & \icescore{96.17}{-0.92} & 83.54 & \icescore{85.98}{+2.44} & 91.46 & \icescore{92.50}{+1.04} & 77.33 & \icescore{78.41}{+1.08} & 90.13 & \icescore{91.20}{+1.07} & 81.15 & \icescore{83.65}{+2.49} & \ICEGainBar{1.420200}{+1.42} \\
EDN-Lite\ICEModelCite{wu2022edn} & 97.84 & \icescore{96.00}{-1.84} & 83.18 & \icescore{86.12}{+2.94} & 92.28 & \icescore{93.00}{+0.72} & 75.68 & \icescore{76.98}{+1.30} & 91.32 & \icescore{91.49}{+0.18} & 83.55 & \icescore{83.47}{-0.08} & \ICEGainBar{0.528492}{+0.53} \\
SDNet\ICEModelCite{su2025sdnet} & 97.09 & \icescore{95.34}{-1.75} & 81.30 & \icescore{85.66}{+4.36} & 91.05 & \icescore{92.63}{+1.58} & 73.96 & \icescore{77.14}{+3.18} & 89.74 & \icescore{91.14}{+1.40} & 79.89 & \icescore{82.68}{+2.78} & \ICEGainBar{2.238773}{+2.24} \\
SDNet-A\ICEModelCite{su2025sdnet} & 98.12 & \icescore{95.30}{-2.82} & 81.11 & \icescore{86.37}{+5.27} & 92.20 & \icescore{93.03}{+0.82} & 77.31 & \icescore{78.22}{+0.91} & 91.49 & \icescore{92.15}{+0.66} & 81.67 & \icescore{83.24}{+1.57} & \ICEGainBar{0.990288}{+0.99} \\
UGRAN-R\ICEModelCite{yuan2025ugran} & 97.80 & \icescore{97.05}{-0.75} & 85.94 & \icescore{86.57}{+0.63} & 92.40 & \icescore{93.65}{+1.26} & 72.32 & \icescore{74.85}{+2.53} & 90.37 & \icescore{91.12}{+0.75} & 83.43 & \icescore{84.39}{+0.96} & \ICEGainBar{1.374469}{+1.37} \\
\bottomrule
\end{tabular}%
}
\par\smallskip\ICETableNoteFont\raggedright\noindent
maxF (\%); subscripts: gain (pp). Right: mean gain across the four external datasets.
\textsuperscript{*}PASCAL-S excluded from expert training.
\par\endgroup
\end{table*}

\textbf{Tasks, datasets, and experts.}
We train a separate ICE corrector for each of three ultrasound segmentation
tasks: cardiac left ventricular cavity, breast lesion, and thyroid nodule
segmentation. We also extend the method to natural-image salient object
detection (SOD). Table~\ref{tab:ice-data} lists the source domains
and external test cohorts. External cohorts come from domains not used
to train the corresponding ICE. Cardiac~R and Cardiac~G were collected at
two collaborating hospitals as part of CardiacUDA~\cite{yang2023graphecho}.
We use R as an auxiliary source and hold out G to evaluate transfer to
an unseen hospital within the same data collection.
Cardiac$_{\mathrm{p}1}$ is a de-identified clinical cohort collected at the First Affiliated Hospital of
Sun Yat-sen University. Breast$_1$, Breast$_2$,
Thyroid$_1$, and Thyroid$_2$ were drawn from the
FOCUS-7D dataset archived on Zenodo~\cite{zenodo21806452}.
The evaluation uses both locally trained and publicly released task weights, as detailed in
Table~\ref{tab:ice-experts}. A configuration is held out if its
expert weights were not used to calibrate that corrector. Across the
four tasks, we evaluate 39 held-out configurations.

\textbf{Evaluation protocol and metrics.}
For each external cohort, the same frozen expert processes uncorrected
(Raw) and ICE-corrected inputs with identical samples, weights, and
expert-specific preprocessing. Video comparisons use the same frame
sequences and, when required by the expert, the same prompts. We score
only annotated frames. When an image has multiple annotations, we
average their scores before averaging across images. We report Dice on
a 0--100 scale for ultrasound and express SOD maxF as a percentage.
Gains are in percentage points. Each held-out expert and external cohort
pair receives equal weight within its task, yielding 104 ultrasound and
32 SOD pairs.

\textbf{Implementation details.}
Ultrasound ICE uses single-channel $256\times256$ inputs and runs for
4,000 pretraining and 3,000 calibration updates. SOD ICE uses
$320\times320$ RGB inputs and runs for 8,000 and 6,000 updates,
respectively. Each input is aspect-preserving letterboxed onto the ICE
canvas, and the unpadded valid region $\Omega$ of the corrected output is
passed directly to each expert's native preprocessing pipeline. Both stages use AdamW with weight decay 0.01 and base
learning rates of $2\times10^{-4}$ for pretraining and $5\times10^{-5}$
for calibration. Evaluation uses exponential moving average (EMA)
weights at the scheduled training endpoint, with an EMA decay of 0.999.
Calibration uses $(\lambda_h,\lambda_c,\beta)=(0.5,0.1,0.1)$.
Label-preserving perturbations vary gamma and contrast in both modalities,
plus depth gain, speckle, and axial smoothing in ultrasound, and brightness,
saturation, channel gains, noise, and blur in RGB.
ICE uses a ResNet-34 structure encoder, a four-layer CNN with image statistics
for the 32-D appearance code, a five-scale residual decoder, and a two-layer
gate (64 hidden units; global average pooling of stride-4 structure features).
During cardiac calibration, MemSAM receives ten frames from the same
recording. The raw and corrected clips share a prompt generated from
the original first annotated frame. The loss is computed on the
sampled annotated frame.

\subsection{Generalization Across Experts and Domains}
\label{sec:generalization-results}

\textbf{Cross-architecture reuse.}
In Tables~\ref{tab:cardiac-static}--\ref{tab:sod-results}, the four
task-specific correctors transfer directly to 39 held-out configurations across
CNNs, Transformers, state-space models, RWKV, KAN, and video networks, spanning
19 locally trained models and 20 public checkpoints. Every held-out
configuration achieves a positive mean external gain. Applied framewise, the
cardiac corrector also serves temporal video experts, improving
E\textsuperscript{3}SAM2, OSA, and GDKVM on both external cohorts and lifting
their mean Cardiac~G Dice from 71.60 to 84.40. Shared correction also narrows
the performance gap across architectures, reducing the cross-expert standard
deviation on external cohorts to 0.15, 0.14, 0.38, and 0.65 times the raw
value in static cardiac, breast, thyroid, and SOD, respectively, while
Fig.~\ref{fig:ice-qualitative} illustrates this convergence toward consistent
object boundaries.

\textbf{Cross-domain generalization.}
Across unseen cohorts, ICE improves 132 of 136 held-out combinations,
including 102 of 104 in ultrasound and 30 of 32 in SOD. External means rise from 74.43 to 86.12
in static cardiac, 72.46 to 78.24 in breast, and 37.12 to 57.46 in thyroid
ultrasound, and by 1.17~pp in SOD maxF. These external gains hold even under
compact source budgets: the cardiac and thyroid correctors are trained on only
1,160 and 537 source images yet generalize to 4,020 and 5,013 external images,
respectively. Worst-case performance also rises, with
every model improving its lowest external score and every task's hardest cohort
improving across all experts. The only four drops are minor, ranging from
$-0.08$ to $-1.40$~pp on strong raw baselines.

\begingroup
\setlength{\parskip}{0pt}
\textbf{Source-domain behavior.}
All 39 held-out configurations improve on auxiliary source domains unseen
during expert training. On primary source domains without domain labels, ICE
holds static CAMUS at 92.98 versus 93.05 raw while lifting cardiac video by
0.17 to 0.39~pp, breast BUS-BRA from 89.38 to 90.23, and thyroid DDTI from
71.82 to 76.80. On DUTS-TR, where public checkpoints fit the training split
tightly, ICE retains 95.30 to 98.59 maxF versus 96.79 to 99.22 raw.
\par\endgroup

\begingroup
\makeatletter
\def\ftype@figure{8}%
\begin{figure*}[!t]
  \centering
  \includegraphics[width=\textwidth]{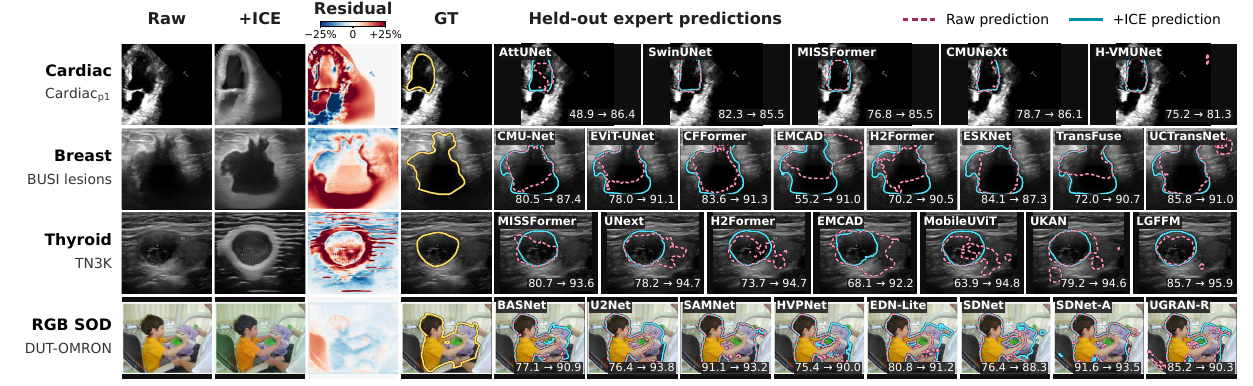}
  \caption{Qualitative comparison on one external sample per task, showing the
  raw and ICE-corrected inputs, signed intensity differences, ground-truth
  masks, and paired predictions from held-out experts. ICE preserves target geometry while
  suppressing background clutter and sharpening object boundaries in ultrasound,
  and concentrating intensity adjustments within the foreground object in RGB
  images, leading distinct architectures to converge toward consistent
  boundaries.}
  \label{fig:ice-qualitative}
\end{figure*}
\endgroup

\begin{figure}[!b]
  \centering
  \includegraphics[width=\columnwidth]{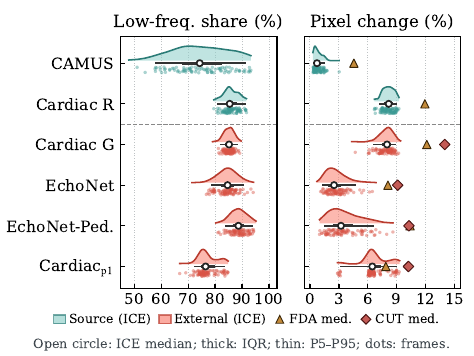}
  \caption{Cardiac correction statistics across all six cohorts, showing the
  low-frequency modification share ($\ge 16$~px, left) and per-frame mean
  absolute intensity change in the unpadded region alongside FDA and CUT
  medians (right).}
  \label{fig:ice-cardiac-response}
\end{figure}

\subsection{Analysis of the Correction Mechanism}
\label{sec:correction-mechanism}

\begin{figure}[!b]
  \centering
  \includegraphics[width=\columnwidth]{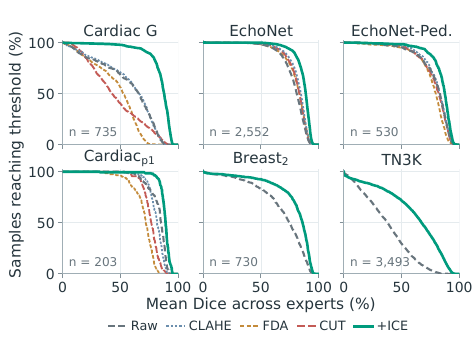}
  \caption{Fraction of samples whose held-out expert-averaged Dice reaches each
  threshold (5, 16, and 7 experts for cardiac, breast, and thyroid), with
  CLAHE, FDA, and CUT overlaid on cardiac cohorts.}
  \label{fig:ice-dice-coverage}
\end{figure}

\textbf{Frequency and boundary stability.}
Fig.~\ref{fig:ice-cardiac-response} summarizes the correction across all six
cardiac cohorts. After removing global brightness offsets, low-frequency
components ($\ge 16$~px) account for a median 74.3\%--88.6\% of modification
energy, showing that ICE primarily adjusts large-scale brightness and contrast.
Without domain labels, median per-frame pixel change is only 0.73\% on source
CAMUS versus 7.99\% on external Cardiac~G, staying consistently smaller and
more domain-adaptive than FDA (4.55\%--12.11\%) and CUT (9.09\%--13.97\% on
external cohorts). Even on the heavily modified Cardiac~R and Cardiac~G
cohorts, fine-texture matching along ground-truth contours yields median
alignment shifts of only 0.5~px and 0~px, while mean expert HD95 in
Table~\ref{tab:input-baselines} drops from 29.65 to 14.58, confirming that ICE
rectifies appearance without distorting anatomical boundaries.

\needspace{2\baselineskip}
\textbf{Sample-level score gains.}
Fig.~\ref{fig:ice-dice-coverage} plots the fraction of samples whose held-out
expert-averaged Dice meets or exceeds each threshold across six external
cohorts. On heavily shifted or challenging cohorts including Cardiac~G,
Breast$_2$, and TN3K, +ICE stays well above Raw across nearly the entire
threshold range, lifting the share of Cardiac~G frames reaching 70\% Dice from
40.00\% to 92.65\%. In contrast, input baselines frequently shift the cardiac
coverage curves leftward below Raw: on Cardiac~G and Cardiac$_{\mathrm{p}1}$,
CUT and FDA degrade 69.7\%--97.5\% of frames relative to Raw, whereas +ICE
shifts all four external cardiac curves distinctly rightward into the
high-accuracy range (degrading only 1.4\% of Cardiac~G frames). Aside from a
minor near-zero tail on TN3K, the cohort gains reflect broad sample-level
recovery rather than isolated outliers.

\begin{table}[!b]
\caption{ICE vs. Conventional Preprocessing on Six Static Cardiac Cohorts:
Dice, HD95, and GPU Latency}
\label{tab:input-baselines}
\centering
\fontsize{8.5}{10.5}\selectfont
\renewcommand{\arraystretch}{1.12}
\setlength{\tabcolsep}{2pt}
\begin{tabular*}{\columnwidth}{@{}l@{\hspace{2pt}\extracolsep{\fill}}rrr@{}}
\toprule
\textbf{Method} & \textbf{Dice (\%)} & \textbf{HD95} & \textbf{GPU (ms)} \\
\midrule
Raw & 71.36 & 29.65 & -- \\
Histogram matching & 62.11 & 53.94 & 0.20 \\
CLAHE~\cite{zuiderveld1994clahe} & 71.77 & 31.32 & 0.42 \\
FDA-style alignment~\cite{yang2020fda} & 64.74 & 55.49 & 0.16 \\
CUT~\cite{park2020cut} & 67.95 & 30.13 & 4.11 \\
SAGE~\cite{li2026sage} & 71.40 & 29.71 & 5.09 \\
ICE & \textbf{86.94} & \textbf{14.58} & 8.78 \\
\bottomrule
\end{tabular*}
\par\smallskip\ICETableNoteFont\raggedright\noindent
Latency measured on RTX 6000 Ada. Params (M) and profiled GFLOPs/frame:
CUT (11.37, 126.5), SAGE (12.47, 16.8), and ICE (29.82, 46.9).
\end{table}

\subsection{Baseline Comparisons and Ablations}
\label{sec:stage-ablation}

\textbf{Baseline comparisons.}
Table~\ref{tab:input-baselines} evaluates three training-free preprocessing
methods, CUT~\cite{park2020cut}, SAGE~\cite{li2026sage}, and ICE across the
six static cardiac cohorts in Table~\ref{tab:cardiac-static}. HD95 is computed
on masks scaled to a 256-pixel long edge. Median correction latency is measured
in FP32 on an NVIDIA RTX 6000 Ada at batch size one, excluding resizing and
expert inference. CUT is trained for 400 epochs on unpaired Cardiac~R and
CAMUS images, while SAGE uses CAMUS and Cardiac~R styles under frozen UNet
supervision.

Evaluating these alternatives reveals a core limitation: generic enhancement or
style transfer improves visual appearance but fails to preserve or refine
boundary structures. Training-free histogram matching,
CLAHE~\cite{zuiderveld1994clahe}, and FDA-style alignment~\cite{yang2020fda}
complete within 0.42~ms per frame, yet all three degrade boundary accuracy,
raising HD95 from 29.65 to over 31.32. Unpaired translation with CUT degrades
both Dice (67.95\%) and HD95 (30.13), while SAGE under frozen UNet leaves mean
Dice virtually unchanged from raw inputs (71.40\% vs.\ 71.36\%). In sharp
contrast, ICE raises mean Dice by 15.58~pp to 86.94\% and more than halves HD95
to 14.58 at 8.78~ms per frame (29.82M parameters, 46.9~GFLOPs), confirming that
task-driven calibration with frozen expert feedback is necessary for robust
cross-domain segmentation. Against test-time adaptation with
VPTTA~\cite{chen2024vptta} on the held-out BatchNorm CNN experts (AttUNet and
CMUNeXt), ICE reaches 85.90\% external mean Dice versus 75.02\% (68.37\% raw)
without requiring source statistics or online optimization.

\begin{table}[!t]
\caption{Comparison with Controlled Joint Retraining in Static Cardiac Segmentation}
\label{tab:cardiac-joint-retraining}
\centering
\fontsize{7.8}{9.2}\selectfont
\setlength{\tabcolsep}{1.0pt}
\renewcommand{\arraystretch}{1.03}
\newcommand{\ICEJointExpertRule}{%
  \noalign{\vskip .34pt{\color{black!24}\hrule height .32pt}\vskip .34pt}}
\begin{tabular*}{\columnwidth}{@{\extracolsep{\fill}}llrrrrrrr@{}}
\toprule
 & & \multicolumn{2}{c}{\textbf{Source}} & \multicolumn{5}{c}{\textbf{External}} \\
\cmidrule(lr){3-4}\cmidrule(l){5-9}
\textbf{Expert} & \textbf{Mode} & \textbf{C} & \textbf{R} &
\textbf{E} & \textbf{G} & \textbf{P} & \textbf{P1} & \textbf{Mean} \\
\midrule
AttUNet\ICEModelCite{oktay2018attention} & Raw & 93.32 & 33.00 & 62.26 & 47.24 & 73.14 & 72.24 & 63.72 \\
 & Joint & 93.42 & 87.09 & 72.08 & 85.84 & 76.43 & 83.45 & 79.45 \\
 & +ICE & 93.31 & 87.03 & 85.02 & 86.03 & 84.18 & 88.35 & \textbf{85.89} \\
\ICEJointExpertRule
SwinUNet\ICEModelCite{cao2023swinunet} & Raw & 92.76 & 44.48 & 87.56 & 63.60 & 82.06 & 86.12 & 79.84 \\
 & Joint & 92.75 & 88.33 & 85.20 & 86.05 & 79.95 & 69.91 & 80.28 \\
 & +ICE & 92.70 & 81.01 & 88.64 & 83.41 & 84.51 & 88.41 & \textbf{86.24} \\
\ICEJointExpertRule
MISSFormer\ICEModelCite{huang2023missformer} & Raw & 93.33 & 42.75 & 88.01 & 66.83 & 83.64 & 88.55 & 81.76 \\
 & Joint & 92.88 & 88.18 & 85.34 & 87.02 & 80.65 & 63.93 & 79.24 \\
 & +ICE & 93.25 & 86.54 & 89.08 & 85.62 & 85.60 & 88.83 & \textbf{87.28} \\
\ICEJointExpertRule
CMUNeXt\ICEModelCite{tang2024cmunext} & Raw & 93.29 & 32.97 & 77.56 & 56.76 & 73.91 & 83.88 & 73.03 \\
 & Joint & 92.91 & 87.36 & 76.53 & 85.92 & 75.97 & 66.82 & 76.31 \\
 & +ICE & 93.17 & 83.59 & 87.09 & 85.02 & 83.13 & 88.38 & \textbf{85.91} \\
\ICEJointExpertRule
H-VMUNet\ICEModelCite{wu2025hvm} & Raw & 92.54 & 33.53 & 79.34 & 51.71 & 80.62 & 83.67 & 73.84 \\
 & Joint & 92.48 & 86.82 & 78.74 & 86.19 & 80.87 & 80.39 & 81.55 \\
 & +ICE & 92.50 & 82.75 & 84.35 & 83.63 & 84.88 & 88.24 & \textbf{85.28} \\
\midrule
\textbf{Mean} & Raw & \textbf{93.05} & 37.35 & 78.95 & 57.23 & 78.67 & 82.89 & 74.43 \\
 & Joint & 92.89 & \textbf{87.56} & 79.58 & \textbf{86.21} & 78.77 & 72.90 & 79.36 \\
 & +ICE & 92.98 & 84.18 & \textbf{86.84} & 84.74 & \textbf{84.46} & \textbf{88.44} & \textbf{86.12} \\
\bottomrule
\end{tabular*}
\par\smallskip\ICETableNoteFont\raggedright\noindent
C, R, E, G, P, and P1 denote CAMUS, Cardiac~R, EchoNet, Cardiac~G,
EchoNet-Pediatric, and Cardiac$_{\mathrm{p}1}$, respectively.
\end{table}

\begin{table}[!b]
\caption{Reference Correction and Full ICE}
\label{tab:stage-ablation}
\centering
\fontsize{8.5}{10.5}\selectfont
\renewcommand{\arraystretch}{1.12}
\begin{tabular*}{\columnwidth}{@{}l@{\extracolsep{\fill}}rrrrr@{}}
\toprule
\textbf{Task} & \textbf{Pairs} & \textbf{Raw} & $\boldsymbol{G_0}$ &
\textbf{ICE} & $\boldsymbol{\Delta}$ \\
\midrule
Cardiac (static) & 20 & 74.43 & 80.28 & \textbf{86.12} & $+5.84$ \\
Breast           & 64 & 72.46 & 73.00 & \textbf{78.24} & $+5.25$ \\
Thyroid          & 14 & 37.12 & 40.25 & \textbf{57.46} & $+17.21$ \\
SOD              & 32 & 85.51 & 84.64 & \textbf{86.68} & $+2.04$ \\
\bottomrule
\end{tabular*}
\par\smallskip\ICETableNoteFont\raggedright\noindent
Equal weight per expert and cohort pair. Scores are Dice (\%) for
ultrasound and maxF (\%) for SOD. $\Delta$ is the gain over $G_0$ in
percentage points, computed before rounding the displayed scores.
\end{table}

\textbf{Joint retraining.}
Under identical data splits and training iterations per expert,
Table~\ref{tab:cardiac-joint-retraining} compares frozen CAMUS-only experts
paired with ICE against joint retraining on CAMUS and Cardiac~R. While joint
retraining successfully adapts to the auxiliary source (Cardiac~R) and its
local variant (Cardiac~G), it overfits to the auxiliary distribution and
degrades severely on further out-of-distribution domains, dropping 9.99~pp
below the CAMUS-only baseline on Cardiac$_{\mathrm{p}1}$. By contrast, ICE
wins all 15 expert--cohort pairs across EchoNet, EchoNet-Pediatric, and
Cardiac$_{\mathrm{p}1}$ while preserving source accuracy, outperforming
per-model joint retraining by 6.76~pp on the external mean (86.12\% vs.\
79.36\%) without updating any expert weights.

\textbf{Complementarity of modules.}
Table~\ref{tab:stage-ablation} isolates first-stage reference correction
($G_0$) from full ICE on matched external pairs. Aligning appearance to a
fixed source reference ($G_0$) raises cardiac external Dice from 74.43\% to
80.28\%, demonstrating that removing global appearance shifts provides a
strong foundation; however, $G_0$ yields minor gains on breast and thyroid
ultrasound and lowers SOD maxF (84.64\% vs.\ 85.51\%). Adding multi-expert
calibration and adaptive gating in the second stage overcomes this limitation,
surpassing $G_0$ across all four tasks by 2.04 to 17.21~pp. This proves that
visual appearance alignment alone is insufficient and must be guided by frozen
expert task gradients to preserve fine anatomical boundaries.

\textbf{Gating dynamics.}
Table~\ref{tab:gating-ablation} replaces the learned gate at inference with
fixed weights of 0.20, 0.50, and 0.80. The fixed baselines expose why no
single global constant handles heterogeneous shifts: a conservative weight
(0.20) preserves source fidelity on CAMUS but severely under-corrects shifted
domains like Cardiac~R and Cardiac~G, whereas a high weight (0.80) degrades
CAMUS accuracy and trails ICE on five cohorts. Although a fixed weight of
0.50 comes closest in aggregate, it still falls behind ICE on four cohorts
and cannot be selected reliably in advance for unseen hospitals. The learned
$\alpha(x)$ distributions explain this advantage, shifting smoothly from mild
adjustment on CAMUS (median 0.16) to stronger correction on heavily shifted
domains (medians up to 0.52) and automatically matching the best fixed setting
on four cohorts. On EchoNet, the gate remains conservative (median 0.25),
allowing fixed 0.80 to edge higher (87.70\% vs.\ 86.84\%). Per-frame gating
thus eliminates the need for cohort-specific tuning while balancing source
fidelity and external generalization.

\begin{table}[!h]
\setlength{\abovecaptionskip}{2pt}
\caption{Fixed vs. Adaptive Cardiac Blending (Dice, \%)}
\label{tab:gating-ablation}
\centering
\fontsize{8.5}{10.5}\selectfont
\setlength{\tabcolsep}{2.2pt}
\renewcommand{\arraystretch}{1.02}
\begin{tabular*}{\columnwidth}{@{}l@{\hspace{2pt}\extracolsep{\fill}}rrrcc@{}}
\toprule
\textbf{Cohort} & 0.20 & 0.50 & 0.80 & ICE & $\alpha(x)$ \\
\midrule
CAMUS & 92.96 & 92.76 & 92.48 & \textbf{92.98} & \ICEAlphaStrip{0.141225}{0.163994}{0.233517} \\
Cardiac R & 67.68 & 83.85 & 83.46 & \textbf{84.18} & \ICEAlphaStrip{0.450479}{0.523116}{0.530746} \\
\addlinespace[1pt]
EchoNet & 86.40 & 87.03 & \textbf{87.70} & 86.84 & \ICEAlphaStrip{0.150871}{0.246169}{0.393032} \\
Cardiac G & 76.83 & 84.63 & 83.98 & \textbf{84.74} & \ICEAlphaStrip{0.475318}{0.522210}{0.532176} \\
EchoNet-Ped. & 84.04 & \textbf{84.53} & 83.55 & 84.46 & \ICEAlphaStrip{0.165632}{0.304404}{0.476587} \\
Cardiac$_{\mathrm{p}1}$ & 87.71 & 88.13 & 87.42 & \textbf{88.44} & \ICEAlphaStrip{0.294881}{0.465482}{0.521513} \\
\midrule
All & 82.60 & 86.82 & 86.43 & \textbf{86.94} & \\
External & 83.75 & 86.08 & 85.66 & \textbf{86.12} & \\
\bottomrule
\end{tabular*}
\par\vspace{2pt}\ICETableNoteFont\raggedright\noindent
Dot: median; green line: 5th--95th percentiles; scale: 0--1.
\end{table}

\begin{table}[!t]
\setlength{\abovecaptionskip}{2pt}
\caption{Ablations of ICE on Static Cardiac~Segmentation~(Dice,~\%)}
\label{tab:single-expert-ablation}
\centering
\fontsize{8.0}{9.8}\selectfont
\setlength{\tabcolsep}{0.7pt}
\setlength{\aboverulesep}{0.8pt}
\setlength{\belowrulesep}{1.1pt}
\renewcommand{\arraystretch}{1.00}
\newcommand{\ICEAblationHeader}[1]{{\fontsize{7.5}{9}\selectfont\bfseries #1}}
\begin{tabular*}{\columnwidth}{@{}l@{\hspace{2.8pt}\extracolsep{\fill}}rrrrrr@{}}
\toprule
 & & \multicolumn{2}{c}{\ICEAblationHeader{Single-expert}} & \multicolumn{3}{c}{\ICEAblationHeader{Multi-expert}} \\
\cmidrule(lr){3-4}\cmidrule(lr){5-7}
\ICEAblationHeader{Breakdown} & \ICEAblationHeader{Raw} & \shortstack[r]{\ICEAblationHeader{UNet}\\{\fontsize{6.2}{7.2}\selectfont\cite{ronneberger2015unet}}} & \shortstack[r]{\ICEAblationHeader{VMUNet}\\{\fontsize{6.2}{7.2}\selectfont\cite{ruan2024vmunet}}} & \ICEAblationHeader{Equal} & \ICEAblationHeader{$\boldsymbol{\mathrm{ICE}_{\mathrm{SS}}}$} & \ICEAblationHeader{ICE} \\
\midrule
\multicolumn{7}{@{}l}{\textit{By held-out expert (four-cohort external mean)}} \\
AttUNet (CNN)\ICEModelCite{oktay2018attention}           & 63.72 & \underline{84.17} & 72.02 & \textbf{86.53} & 78.76 & 85.89 \\
SwinUNet (Trans.)\ICEModelCite{cao2023swinunet}       & 79.84 & \underline{82.71} & 81.64 & \textbf{86.60} & 83.52 & 86.24 \\
MISSFormer (Trans.)\ICEModelCite{huang2023missformer}     & 81.76 & \underline{86.10} & 85.97 & \textbf{87.43} & 85.04 & 87.28 \\
CMUNeXt (CNN)\ICEModelCite{tang2024cmunext}           & 73.03 & \underline{83.66} & 76.38 & 82.75 & 81.91 & \textbf{85.91} \\
H-VMUNet (Mamba)\ICEModelCite{wu2025hvm}        & 73.84 & 80.22 & \underline{81.15} & \textbf{85.90} & 81.79 & 85.28 \\
\addlinespace[0.5pt]
\textit{Expert spread (max--min)} & 18.04 & \underline{5.88} & 13.95 & 4.68 & 6.28 & \textbf{2.00} \\
\midrule
\multicolumn{7}{@{}l}{\textit{By cohort (mean over five held-out experts)}} \\
CAMUS (src.)            & 93.05 & 92.93 & \underline{92.97} & 93.00 & \textbf{93.09} & 92.98 \\
Cardiac R (aux.)        & 37.35 & \underline{73.44} & 59.01 & 82.04 & 67.99 & \textbf{84.18} \\
\addlinespace[0.5pt]
EchoNet                 & 78.95 & 84.29 & \underline{86.47} & \textbf{87.68} & 81.39 & 86.84 \\
Cardiac G               & 57.23 & \underline{80.20} & 68.00 & 83.19 & 77.09 & \textbf{84.74} \\
EchoNet-Ped.            & 78.67 & 83.07 & \underline{83.31} & \textbf{84.70} & 82.33 & 84.46 \\
Cardiac$_{\mathrm{p}1}$ & 82.89 & \underline{85.93} & 79.96 & 87.79 & 88.01 & \textbf{88.44} \\
\midrule
External mean           & 74.43 & \underline{83.37} & 79.43 & 85.84 & 82.20 & \textbf{86.12} \\
All-cohort mean         & 71.36 & \underline{83.31} & 78.28 & 86.40 & 81.65 & \textbf{86.94} \\
\bottomrule
\end{tabular*}
\par\vspace{1.5pt}\ICETableNoteFont\raggedright\noindent
\textbf{Bold}: best Dice or smallest spread; \underline{underline}: stronger single-expert variant.
Equal uses uniform weights for the three experts. $\mathrm{ICE}_{\mathrm{SS}}$ uses the same three experts and optimizes image and task losses jointly from the first update.
Spread uses displayed values.
\end{table}

\textbf{Expert scaling.}
Table~\ref{tab:single-expert-ablation} reveals that single-expert calibration
suffers from architectural bias: UNet supervision favors CNNs while
marginalizing Mamba-based H-VMUNet, whereas VMUNet supervision degrades CNN
experts and induces negative transfer on Cardiac$_{\mathrm{p}1}$ (yielding a
large 13.95~pp cross-architecture spread). Equal weighting across three
representative experts mitigates this bias, lifting the external mean to
85.84\% and narrowing the spread to 4.68~pp, yet still leaves CMUNeXt 3.16~pp
below ICE (82.75\% vs.\ 85.91\%). Incorporating MGDA gradient
coordination resolves these conflicting updates to protect the weakest held-out
architecture, tightening the cross-architecture spread by more than half to
2.00~pp while reaching 86.12\% external and 86.94\% overall Dice. Optimizing image and multi-expert task losses jointly
from scratch in a single stage ($\mathrm{ICE}_{\mathrm{SS}}$) drops external
mean Dice to 82.20\% and widens the spread to 6.28~pp, confirming the need to
decouple reference pretraining from multi-expert calibration.

\begin{table}[!t]
\setlength{\abovecaptionskip}{2pt}
\caption{Paired Wilcoxon Significance Tests Across Tasks and Cohorts}
\label{tab:wilcoxon}
\centering
\fontsize{7.8}{9.4}\selectfont
\setlength{\tabcolsep}{2pt}
\setlength{\aboverulesep}{0.8pt}
\setlength{\belowrulesep}{1.0pt}
\renewcommand{\arraystretch}{0.98}
\begin{tabular*}{\columnwidth}{@{}l@{\hspace{4pt}\extracolsep{\fill}}rrrr@{}}
\toprule
\textbf{Cohort} & \textbf{$n$} & \textbf{$\Delta$ Med.} & \textbf{Win (\%)} & \textbf{$p_{\mathrm{Holm}}$} \\
\midrule
\multicolumn{5}{@{}l}{\textbf{+ICE vs.\ Raw:} \textit{Cardiac (5 experts, Dice pp)}} \\
CAMUS (src.) & 75 & $-0.00$ & 48.0 & $0.472$ \\
Cardiac G & 147 & $+22.53$ & 99.3 & $<0.001$ \\
EchoNet & 1,276 & $+6.59$ & 96.7 & $<0.001$ \\
EchoNet-Ped. & 151 & $+3.20$ & 95.4 & $<0.001$ \\
Cardiac$_{\mathrm{p}1}$ & 203 & $+4.15$ & 89.2 & $<0.001$ \\
\addlinespace[1.5pt]
\multicolumn{5}{@{}l}{\textbf{+ICE vs.\ Raw:} \textit{Breast (16 experts, Dice pp)}} \\
BUSI & 647 & $+2.61$ & 68.9 & $<0.001$ \\
UDIAT & 163 & $+1.97$ & 71.2 & $<0.001$ \\
Breast$_1$ & 503 & $+0.92$ & 64.6 & $<0.001$ \\
Breast$_2$ & 730 & $+7.56$ & 87.4 & $<0.001$ \\
\addlinespace[1.5pt]
\multicolumn{5}{@{}l}{\textbf{+ICE vs.\ Raw:} \textit{Thyroid (7 experts, Dice pp)}} \\
TN3K & 3,493 & $+22.88$ & 84.7 & $<0.001$ \\
Thyroid$_2$ & 1,520 & $+14.66$ & 79.9 & $<0.001$ \\
\addlinespace[1.5pt]
\multicolumn{5}{@{}l}{\textbf{+ICE vs.\ Raw:} \textit{RGB SOD (8 experts, adpF $\times 100$)}} \\
ECSSD & 1,000 & $+0.46$ & 65.8 & $<0.001$ \\
DUT-OMRON & 5,168 & $+0.41$ & 59.2 & $<0.001$ \\
HKU-IS & 4,447 & $+0.38$ & 63.0 & $<0.001$ \\
DUTS-TE & 5,018 & $+0.84$ & 64.1 & $<0.001$ \\
\midrule
\multicolumn{5}{@{}l}{\textbf{+ICE vs.\ Best Baseline:} \textit{Cardiac (5 experts, Dice pp)}} \\
Cardiac G (CLAHE) & 147 & $+21.38$ & 99.3 & $<0.001$ \\
EchoNet (CLAHE) & 1,276 & $+3.57$ & 90.0 & $<0.001$ \\
EchoNet-Ped.\ (Hist.) & 151 & $+2.98$ & 80.8 & $<0.001$ \\
Cardiac$_{\mathrm{p}1}$ (CLAHE) & 203 & $+6.95$ & 97.5 & $<0.001$ \\
\bottomrule
\end{tabular*}
\par\vspace{1.5pt}\ICETableNoteFont\raggedright\noindent
Two-sided paired Wilcoxon tests with Holm correction on expert-averaged scores grouped at the coarsest independent unit (patient, recording, or image).
\end{table}

\textbf{Statistical significance.}
To rule out outlier-driven means or within-video correlation,
Table~\ref{tab:wilcoxon} tests expert-averaged scores at the coarsest
independent unit. Across all four tasks and 14 unseen domains, ICE yields
positive median gains, 59.2\%--99.3\% win rates, and significant improvements
over Raw ($p_{\mathrm{Holm}}<0.001$, including SOD MAE) while preserving source
fidelity on CAMUS ($p_{\mathrm{Holm}}=0.472$), and beats each cardiac cohort's
strongest baseline in 80.8\%--99.3\% of cases ($p_{\mathrm{Holm}}<0.001$; HD95
$<0.01$). The largest median gains arise under the severest shifts (+22.53~pp
on Cardiac~G, +22.88~pp on TN3K, and +14.66~pp on Thyroid$_2$), and
pixel-hash deduplication on breast leaves every test result unchanged.

\subsection{Failure Analysis}
\label{sec:failure-analysis}

\begin{figure}[!ht]
  \centering
  \includegraphics[width=\columnwidth]{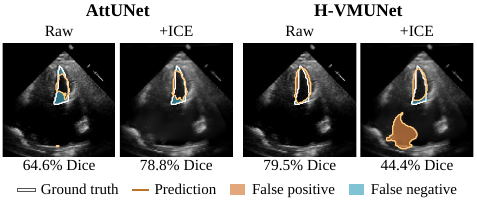}
  \caption{Raw and ICE-corrected predictions from two held-out experts on
  the same end-systolic EchoNet frame.}
  \label{fig:ice-failure}
\end{figure}

Among 4,020 frames from four external cardiac cohorts evaluated with five
held-out experts, 106 showed both a Dice gain of more than 5~pp for one
expert and a drop of more than 5~pp for another. In Fig.~\ref{fig:ice-failure}, the same
correction reduces missed foreground for AttUNet but produces a disconnected
false positive for H-VMUNet. These opposing responses motivate adding local
anatomical constraints to shared input correction.

\section{Conclusion}
\label{sec:conclusion}

ICE is not a generic image enhancer; it decouples imaging-shift adaptation from
individual predictors into the shared input space, learning a reusable
transformation from heterogeneous frozen representative experts that transfers
directly to unseen frozen models. Rather than relying solely on each model to
seek invariant commonalities in feature space, ICE proactively handles imaging
differences at the input before expert-specific preprocessing, preserving
spatial structure through reference pretraining and reconciling architectural
preferences via input-adaptive, multi-expert gradient coordination. Trained
once per task, ICE improves 132 of 136 external combinations across 39 held-out
static and video configurations spanning three ultrasound tasks and RGB salient
object detection, while outperforming per-model joint retraining on external
cardiac cohorts by 6.76 percentage points. More broadly, externalizing
difference handling into an expert-calibrated shared input space points beyond
domain generalization alone toward wider vision settings where diverse
fixed-weight models must operate under shifting conditions; extending
calibration to gradient-free black-box experts and adding local anatomical
constraints are concrete directions for future work.

\needspace{5\baselineskip}
\bibliographystyle{IEEEtran}
\bibliography{references}

\end{document}